\pdfoutput=1
\documentclass{article} %
\usepackage{iclr2025_conference,times}

\usepackage{amsmath,amsfonts,bm}

\def\eqref#1{equation~\ref{#1}}

\def\1{\bm{1}}

\DeclareMathAlphabet{\mathsfit}{\encodingdefault}{\sfdefault}{m}{sl}
\SetMathAlphabet{\mathsfit}{bold}{\encodingdefault}{\sfdefault}{bx}{n}

\usepackage{xr-hyper} %
\usepackage{hyperref}
\usepackage{url}
\usepackage{booktabs}
\usepackage{graphicx}
\usepackage{xcolor}
\usepackage{multirow}
\usepackage{longtable}
\usepackage{array}
\usepackage{amssymb}
\usepackage{microtype}
\usepackage{tikz}
\usetikzlibrary{arrows.meta,decorations.pathreplacing}
\definecolor{okblue}{HTML}{56B4E9}
\definecolor{okred}{HTML}{D55E00}
\definecolor{okgreen}{HTML}{009E73}

\title{Muon Can Fail Silently on Small Blocks}

\iclrfinalcopy
\author{Jinhua Wang, Leo Brunswic, Biswa Sengupta\\
LLM Suite, JP Morgan Chase \& Co\\
\texttt{jinhua.wang@jpmorgan.com}, \texttt{leo.brunswic@jpmorgan.com},\\
\texttt{biswa.sengupta@jpmorgan.com}}

\makeatletter
\newcommand{\disclaimerfootnote}[1]{\begingroup\renewcommand\thefootnote{}%
  \long\def\@makefntext##1{\noindent##1}\footnotetext{#1}\endgroup}
\makeatother

\newcommand{\lnm}[1]{\nolinkurl{#1}}
\newcommand{\stm}[1]{\nolinkurl{#1}\textsuperscript{\dag}}

\begin{document}

\maketitle
\lhead{Preprint. December 2026}
\disclaimerfootnote{\scriptsize\textbf{Disclaimer:} This paper was prepared for informational purposes by the LLM Suite group of JP Morgan Chase and its affiliates (``JPMC'') and is not a product of the Research Department of JP Morgan. JP Morgan makes no representation, warranty or undertaking whatsoever and disclaims all liability for the completeness, accuracy or reliability of the information contained herein. This document is not intended as investment research or investment advice, or a recommendation, offer or solicitation for the purchase or sale of any security, financial instrument, financial product or service, or to be used in any way for evaluating the merits of participating in any transaction, and shall not constitute a solicitation under any jurisdiction or to any person, if such solicitation under such jurisdiction or to such person would be unlawful. \copyright\ 2026 JP Morgan Chase \& Co. All rights reserved.\\[2pt]
Preprint. December 2026.}

\begin{abstract}
We identify silent failures of the Muon optimizer on small blocks, such as single attention heads or experts; these failures can pose as architectural effects.
Muon orthogonalizes each update with a few polynomial steps, often in bfloat16, and on small blocks rounding can exceed the iteration's safety margin and make it diverge.
Unguarded, the iteration failed in 6 of 8 pre-registered runs of a hybrid linear-attention model with per-head blocks.
Half of the failed runs ended with a normal loss: normalized queries and keys can hide a blown-up block.
No pre-registered run with a more precise fp16 iteration or a slightly wider margin failed.
In our runs, Muon on whole matrices removed the failure from attention heads, whose blocks then merge into one large matrix, but not from experts, which stay small.
Orthogonalizing a layer's expert output matrices jointly did not make failures detectably rarer in a pre-registered test.
One such failure made our architecture search wrongly conclude that a linear-attention layer needs a lower bound on its decay; we give a checklist against such failures.
\end{abstract}

\section{Introduction}
\label{sec:intro}

\begin{figure}[t]
\centering
\includegraphics[width=\linewidth]{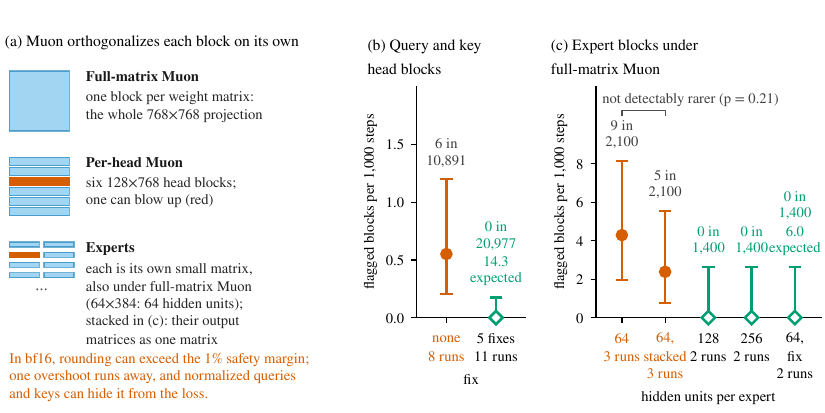}
\caption{\textbf{Muon's bf16 orthogonalization can fail silently on small blocks.} (a)~Blocks that Muon orthogonalizes separately. (b,~c)~Flagged blocks (failed orthogonalizations) per 1,000 steps (95\% intervals) in pre-registered runs: heads without and with one of five fixes (full-matrix Muon among them); experts by width, and a stacked variant.}
\label{fig:synopsis}
\end{figure}

Muon~\citep{jordan2024muon,liu2025muonscalable} orthogonalizes each update with a few polynomial steps, often in bfloat16 (bf16), and recent models apply it to small blocks: single attention heads (\emph{per-head Muon}) or experts~\citep{kimik3,qwen38next}.
We show that on such blocks the iteration can fail silently (Figure~\ref{fig:synopsis}).
Full-matrix Muon treats each weight matrix as one block, so a projection's heads form one large block; in our runs it removed the failure from heads.
It changes nothing for experts, each its own matrix: at equal total width, experts with 64 hidden units failed 4.3 times per 1{,}000 steps, wider ones never.
Orthogonalizing a layer's expert output matrices as one stacked matrix, as one framework did until a fix~\citep{xtuner1582}, is a different optimizer~\citep{zhang2026teon,tang2026tuon}.
In our pre-registered test it did not make failures detectably rarer (5 against 9 flagged blocks in the same number of steps, $p=0.21$).

What removes the failure is more precision or more margin: no pre-registered run with an fp16 iteration or a 2--5\% safety margin failed, for heads or experts.
Polar Express~\citep{amsel2025polar}, the polynomial schedule that Qwen3.8-Next uses~\citep{qwen38next}, keeps a 1\% safety margin for rounding.
According to its authors, it addresses finite-precision issues so that it is practical in bf16.
Closest to ours, the Step 3.5 Flash report attributes rare, non-deterministic loss spikes to extreme outliers of the bf16 Polar Express iteration, despite its recommended safety scaling~\citep{step35flash}.
It removes them with an fp16 iteration, but it does not say which blocks produced the outliers.
In arXiv abstracts, GitHub issues and the technical reports cited here we found no report that locates a divergence of the iteration in small blocks or shows that such a divergence can stay silent.

We met this failure in an architecture search run by an autonomous research agent, which trained 124M-parameter models from scratch and wrote falsifiable predictions before every round.
One configuration, Kimi Delta Attention (KDA;~\citealp{kimilinear}) without the decay lower bound that Kimi K3 uses~\citep{kimik3}, produced a non-finite loss at step 95.
We first recorded that the bound is needed for stable training, and the agent even predicted that a rerun would diverge again (Appendix~\ref{app:predictions}).
The rerun trained normally.
An instrumented rerun later showed that the orthogonalization inside Muon had diverged on one head block of one key projection, one step before the loss became non-finite.
The same failure had also corrupted weights silently in two other runs, whose loss curves looked normal (Appendix~\ref{app:incident}).

Our contributions are:
\begin{itemize}
\item \textbf{A silent failure mode.} On per-head and small expert blocks, Muon's bf16 iteration can diverge, and normalized queries and keys can hide the blow-up from the loss (Sections~\ref{sec:background} and~\ref{sec:unguarded}).
\item \textbf{A mechanism.} Near the upper end of the early steps' design ranges the polynomial's terms cancel about 25-fold, so bf16 rounding can exceed the 1\% margin; Lean proves the exact-arithmetic part (Section~\ref{sec:mechanism}).
\item \textbf{A pre-registered study.} Unguarded, the iteration failed in 6 of 8 runs; an fp16 iteration or a wider margin removed the failure, and full-matrix Muon removed it only from heads (Section~\ref{sec:study}; Figure~\ref{fig:synopsis}).
\item \textbf{A false architectural effect.} One failure made our search conclude that KDA needs its decay lower bound; a five-item checklist guards against such failures (Section~\ref{sec:consequences}).
\end{itemize}
We did not see the failure in 102{,}512 blocks of nine pretrained models without KDA or small experts (Section~\ref{sec:limitations}).

\section{Background: Muon, blocks and normalized heads}
\label{sec:background}

\paragraph{Muon and Polar Express.}
For a matrix parameter with momentum $M$, Muon~\citep{jordan2024muon} applies the update $-\eta\, s\, O$, where $O$ approximates the polar factor $\mathrm{polar}(M)=UV^\top$ of the reduced singular value decomposition $M=U\Sigma V^\top$.
Following \citet{liu2025muonscalable}, the scale $s=0.2\sqrt{\max(m,n)}$ for an $m\times n$ block lets one learning rate serve Muon and AdamW~\citep{loshchilov2019adamw}.
Our implementation computes $O$ with an odd matrix polynomial iteration, $X_{k+1}=a_kX_k+(b_kA_k+c_kA_k^2)X_k$ with $A_k=X_kX_k^\top$, started from $X_0=M/(1.01\,\|M\|_F)$.
In exact arithmetic each step keeps the singular vectors and maps every singular value by an odd quintic:
\begin{equation}\label{eq:step}
U\,\mathrm{diag}(\sigma)\,V^\top\ \longmapsto\ U\,\mathrm{diag}\big(p_k(\sigma)\big)\,V^\top,\qquad p_k(\sigma)=a_k\sigma+b_k\sigma^3+c_k\sigma^5 .
\end{equation}
This holds for every block written as a reduced singular value decomposition, so it covers rectangular head and expert blocks.
Polar Express~\citep{amsel2025polar} chooses $(a_k,b_k,c_k)$ as the minimax-optimal odd quintic on a design interval $[\ell_k,u_k]$, meant to contain the singular values after step $k-1$.
It evaluates each polynomial at $\sigma/1.01$, which leaves a 1\% safety margin for rounding (its code calls this the safety factor): step $k$ accepts values up to $1.01\,u_k$.
We use its default coefficients and the first eight of its ten steps, with the matrix products in bf16 (Appendix~\ref{app:mech}).

\paragraph{Per-head, full-matrix and expert blocks.}
For a projection $W\in\mathbb{R}^{Hd_h\times d}$ that produces $H$ heads, full-matrix Muon orthogonalizes the whole $Hd_h\times d$ momentum at once.
Per-head Muon instead splits it into $H$ blocks of shape $d_h\times d$ and orthogonalizes each block on its own~\citep{kimik3,deepspeed8384,fan2026pion}.
In our KDA layers each query and key projection has six heads, so each head block is $128\times768$.
Every expert of a mixture of experts is a separate matrix, so standard per-matrix Muon orthogonalizes it as its own block, also when all dense projections are orthogonalized whole.

\paragraph{Normalized heads hide a blow-up.}
KDA normalizes the query and key of every head, so the size of a blow-up that stays finite does not reach the loss, and the blown-up head stops learning.
Kimi Delta Attention~\citep{kimilinear} is a linear-attention layer whose heads keep a $d_h\times d_h$ state, decayed by a learned per-channel retention factor and updated by the delta rule~\citep{schlag2021linear,yang2024deltanet}.
Kimi K3 bounds the log-decay from below~\citep{kimik3}.
KDA passes the query and key of each head through a short convolution and a Swish activation and then normalizes them~\citep{kimilinear,yang2024fla}.
Without the convolution and the activation, the normalized head $\hat q(W_h)=W_hx/\|W_hx\|$ satisfies, for every $c>0$,
\begin{equation}\label{eq:scale}
\hat q(cW_h)=\hat q(W_h),\qquad \nabla\mathcal{L}(cW_h)=c^{-1}\,\nabla\mathcal{L}(W_h),
\end{equation}
where $\mathcal{L}$ is any loss that depends on $W_h$ only through $\hat q$, so the scale of the weights sets the effective learning rate~\citep{vanlaarhoven2017l2,arora2019autorate}.
Multiplying $W_h$ by $10^{20}$ thus changes nothing downstream of this map until a product overflows, and it shrinks the gradient by the same factor: the head stops learning.
Our Lean statements are about this simpler map; with KDA's convolution and Swish the head is only approximately scale-invariant, but a blown-up block still freezes it (Appendix~\ref{app:mech}).
In our runs such a corrupted head was \emph{silent}: the loss curve showed nothing, and only the weights showed the damage.

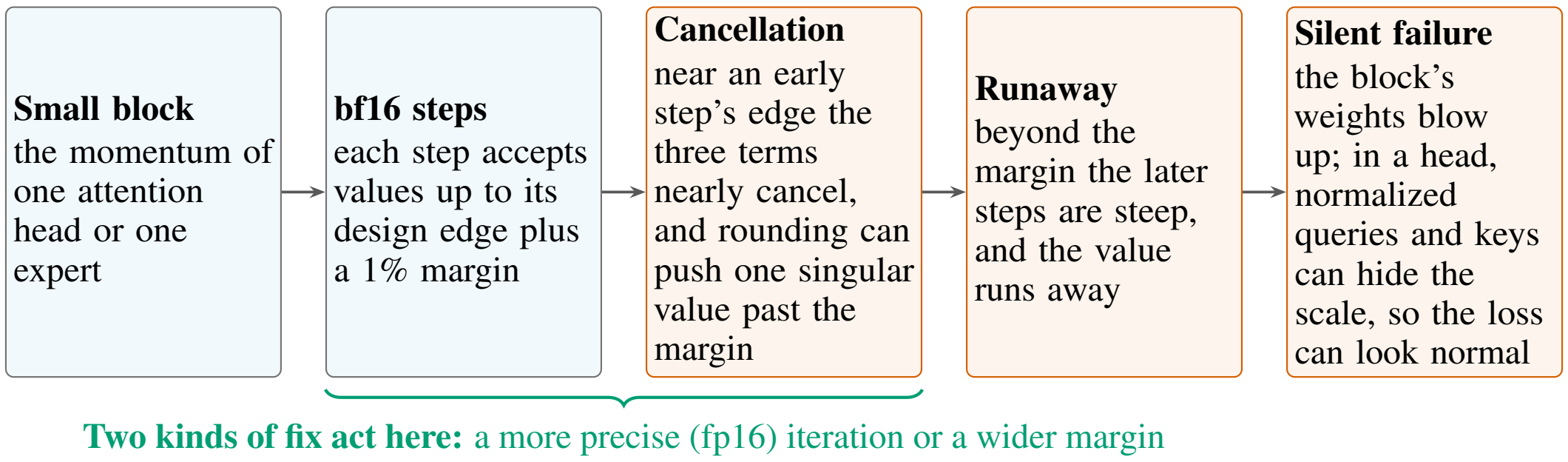
\begin{figure}[t]
\centering
\begin{tikzpicture}[font=\footnotesize,
  link/.style={draw=black!55, fill=okblue!8, rounded corners=2pt, align=left, text width=66pt, inner sep=2pt,
               execute at begin node={\hyphenpenalty=10000\exhyphenpenalty=10000},
               minimum height=94pt, anchor=north west},
  bad/.style={link, draw=okred, fill=okred!7},
  arr/.style={-{Stealth[length=4pt]}, line width=0.7pt, black!65}]
\node[link] (b1) at (0pt,0pt) {\textbf{Small block}\\[1pt]the momentum of one attention head or one expert};
\node[link] (b2) at (81.5pt,0pt) {\textbf{bf16 steps}\\[1pt]each step accepts values up to its design edge plus a 1\% margin};
\node[bad]  (b3) at (163pt,0pt) {\textbf{Cancellation}\\[1pt]near an early step's edge the three terms nearly cancel, and rounding can push one singular value past the margin};
\node[bad]  (b4) at (244.5pt,0pt) {\textbf{Runaway}\\[1pt]beyond the margin the later steps are steep, and the value runs away};
\node[bad]  (b5) at (326pt,0pt) {\textbf{Silent failure}\\[1pt]the block's weights blow up; in a head, normalized queries and keys can hide the scale, so the loss can look normal};
\foreach \a/\b in {b1/b2, b2/b3, b3/b4, b4/b5} \draw[arr] (\a.east) -- (\b.west);
\draw[okgreen, line width=0.8pt, decorate, decoration={brace, mirror, amplitude=4pt}]
  ([yshift=-3pt]b2.south west) -- ([yshift=-3pt]b3.south east)
  node[midway, below=5pt, text=okgreen]
  {\textbf{Two kinds of fix act here:} a more precise (fp16) iteration or a wider margin};
\end{tikzpicture}
\caption{\textbf{How the bf16 iteration can fail silently on a small block.} Each box is one link of the chain that Sections~\ref{sec:background} and~\ref{sec:mechanism} describe; in our runs a more precise iteration or a wider margin broke the chain at the second and third links (green).}
\label{fig:chain}
\end{figure}

\section{Mechanism: a thin margin at a steep edge}
\label{sec:mechanism}

The bf16 iteration fails because, near the upper edges of the early design intervals, each step is steep and its polynomial is evaluated with heavy cancellation (Figure~\ref{fig:chain}).
Each early step maps the end of its margin to just below the next design edge, and beyond the margin it is steep (Appendix~\ref{app:mech}, Figure~\ref{fig:mechanism}).

\begin{figure}[t]
\centering
\includegraphics[width=\linewidth]{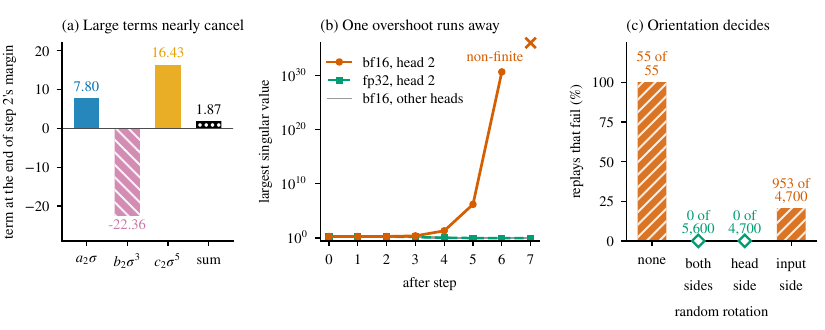}
\caption{Why the bf16 iteration can fail. (a) At the end of step 2's margin, its three terms nearly cancel. (b) Replayed update: one head block overshoots in bf16 and runs away; in fp32 it converges. (c) Failures recur as recorded, not after random two-sided or head-side rotations.}
\label{fig:mech}
\end{figure}

\paragraph{Large terms nearly cancel.}
Near the upper edges of the early design intervals the three terms of $p_k$ are large and nearly cancel (Figure~\ref{fig:mech}a).
Their absolute values add up to $\kappa_k(\sigma)$ times the result, and $\kappa_k(\sigma)$, the condition number of evaluating $p_k$ at $\sigma$~\citep{langlois2006horner}, bounds how much the step amplifies rounding.
If each term carries a relative error of at most $u$, the step is off by at most
\begin{equation}\label{eq:round}
\big|\tilde p_k(\sigma)-p_k(\sigma)\big|\ \le\ u\,\kappa_k(\sigma)\,p_k(\sigma),\qquad
\kappa_k(\sigma)=\frac{|a_k\sigma|+|b_k\sigma^3|+|c_k\sigma^5|}{p_k(\sigma)},
\end{equation}
the standard rounding-error bound for a sum~\citep{higham2002accuracy}, and the bound is attained.
This per-term rounding model is an assumption: Lean proves the bound under it, not for IEEE rounding.
At the end of the margin, $\kappa_k$ is about 25 for the first three steps and about 22 for the fourth.

\paragraph{A 1\% margin is thin in bf16.}
The bf16 format keeps 8 significand bits, a unit roundoff of $u=2^{-8}\approx0.4\%$.
Near the edge a step can therefore be off by about $25\times0.4\%\approx10\%$, ten times the safety margin.
The bound is a worst case: under the model it is reached when the errors of the three terms all push the same way.
In a matrix we expect this to require rounding errors of the matrix products that line up with one singular direction.

\paragraph{bf16 rounding is the trigger.}
In the replay of a saved update, the largest singular value of one head block after step 1 was $1.998$ in bf16 and $1.965$ in fp32 (Figure~\ref{fig:mech}b).
Exact arithmetic cannot produce the bf16 value: the first two steps keep every singular value of a normalized block below $1.9661$.
Its rounding error of $0.033$ exceeds the room of $0.020$ between the largest exact value and the end of the next step's margin.

One such overshoot is enough.
In exact arithmetic, any singular value of at least $1.991$ that enters the next step ends the iteration beyond the largest finite bf16 and fp32 numbers (\lnm{escape_1991}).
The same block converged in fp32, in fp16 and with a 2\% safety margin.

\paragraph{Orientation decides, not conditioning.}
Failed blocks fail again as they are but not after random two-sided rotations, which keep their spectra (Figure~\ref{fig:mech}c).
In the pre-registered replication, the replays reproduced all 55 failures from 24 runs.
Under random two-sided rotations the same blocks were flagged in 0 of 5{,}600 trials.
For the 47 failed query and key blocks, rotating only the head side removed the failure in every trial.
Rotating only the input side left it in 20\% of the trials.

The dependence on orientation is a property of the rounding.
In exact arithmetic the orientation cannot matter.
The iteration commutes with orthogonal changes of coordinates on both sides (\lnm{polyIter_rotate}), and no entry of its final iterate exceeds 1 in any orientation.
Our hypothesis is that rounding errors add up when a block's dominant singular directions align with a few coordinates, a principle known from quantization~\citep{chee2023quip}.
Conditioning alone does not explain the failures: the failed blocks had moderate condition numbers, and synthetic matrices with random singular vectors never diverged (Appendix~\ref{app:mech}).

\section{Most unguarded runs failed, and cheap fixes removed the failure}
\label{sec:study}

We train the KDA hybrid with Block Attention Residuals~\citep{chen2026attnres} on FineWeb-Edu~\citep{penedo2024fineweb} for 0.5B tokens, or 1{,}907 steps (Appendix~\ref{app:study}).
An \emph{event}, or flagged block, is a block whose iterate has a non-finite entry or an entry above $1.5$, which exact arithmetic never produces; we also call it a failure of the orthogonalization.
The \emph{SVD guard} recomputes such a block by an fp32 (single-precision) singular value decomposition; runs with \emph{no guard} only log it and apply it as computed.
In the training runs, our fp32 iteration rounds the inputs of its matrix products to TF32 (TensorFloat-32), whose unit roundoff is that of fp16.

\begin{figure}[t]
\centering
\includegraphics[width=\linewidth]{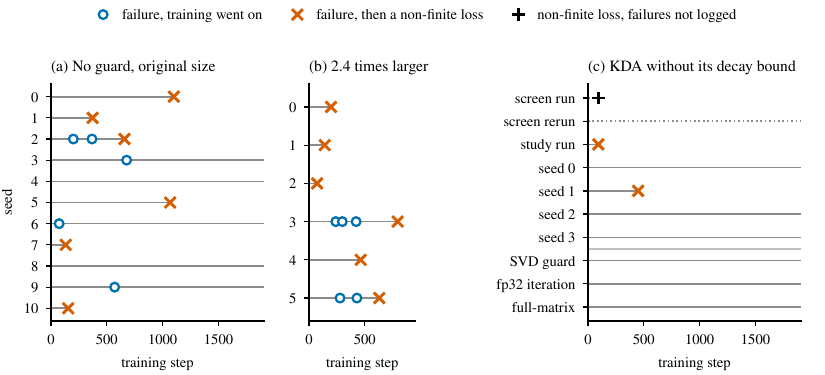}
\caption{Training runs, one row each. Circles: failures after which training went on; crosses: failures followed by a non-finite loss; plus: a non-finite loss in an uninstrumented run. (a, b) Unguarded per-head bf16 seeds of Section~\ref{sec:unguarded}; seeds 0--2 in (a) and 0--1 in (b) predate the pre-registration.}
\label{fig:runs}
\end{figure}

\subsection{Without a guard, most seeds failed, some of them silently}
\label{sec:unguarded}
Without a guard, the orthogonalization failed in 9 of 11 seeds of per-head bf16 training, and training diverged in 6 of them (Figure~\ref{fig:runs}a).
Of the eight pre-registered seeds, 6 failed and 3 diverged, fewer divergences than we had predicted (Appendix~\ref{app:predictions}).
Every divergence came right after a failure: the training loss was non-finite from the next step on.
In three of the eight pre-registered unguarded runs the failure was silent: training finished with a normal loss while a query or key projection held entries up to $2.1\times10^{20}$.

\paragraph{A lower learning rate did not prevent it.}
At half the learning rate, the original seed had no event, against our prediction, but all three further pre-registered seeds diverged.
The pre-registered one-sided test gives no sign that halving the learning rate makes the failure rarer ($p = 0.994$; Appendix~\ref{app:predictions}).

\paragraph{A larger model failed more often.}
At 2.4 times the size and the same schedule, the failure was 3.6 times as frequent per step.
Without the guard, all six per-head bf16 runs at this size diverged, the four pre-registered ones later than we had predicted, and the cheap fixes of Section~\ref{sec:fixes} held at this size too (Figure~\ref{fig:runs}b; Appendix~\ref{app:study}).
One of its 18 failures with the guard was in a value block, against our prediction that all would hit queries and keys (Appendix~\ref{app:predictions}).

\subsection{Cheap fixes removed the failure}
\label{sec:fixes}
More precise iterations, full-matrix Muon and larger safety margins removed the failure from head blocks (Figure~\ref{fig:synopsis}b).
We tested an fp32 iteration with TF32 products, an fp16 iteration, full-matrix Muon and a 2--5\% safety margin.
They had no event in 22 runs, where the unguarded rate predicts 14.3 for the 11 pre-registered ones, and the Newton--Schulz quintic had none either.

\paragraph{Losses and cost.}
In the pre-registered replication, the fp16 iteration and the 2\% safety margin ended 0.008 and 0.009 nats above the fp32 iteration.
This exceeds the 0.004 we had predicted, but with two or three seeds per arm these differences are not distinguishable from zero (Appendix~\ref{app:predictions}).
Checking every block for a failure cost 0.54--0.73\% of a training step in our three models.
Recomputing a flagged projection by an SVD took 34.6\,ms, more than the 10\,ms we had predicted.

\subsection{Expert blocks: full-matrix Muon cannot reach them}
\label{sec:experts}
The smaller the experts, the more often they failed, also under full-matrix Muon, since standard per-matrix Muon leaves every expert a separate block.
In a pre-registered comparison at equal total and active expert width, expert blocks with 64 hidden units failed 4.29 times per 1{,}000 steps.
Those with 128 or 256 hidden units did not fail once in 1{,}400 steps each (Figure~\ref{fig:synopsis}c).
The comparison covered the first 700 steps of training, with two or three seeds each and full-matrix Muon with the SVD guard.

An fp16 iteration or a 2\% safety margin removed the failure here as well, with no event in 8 runs.
Across the mixture-of-experts runs of our search, expert blocks failed in KDA, Gated DeltaNet and attention-only models, always in the experts' output blocks.
The one unguarded run among them survived its failures silently (Appendix~\ref{app:experts}).

\paragraph{Orthogonalizing the experts jointly.}
Since each expert stays its own small matrix, we also orthogonalized each layer's expert output blocks jointly, as one matrix, in a pre-registered test.
We had predicted fewer failures, but they were not detectably rarer: 5 flagged blocks against 9 under per-expert orthogonalization in the same number of steps (one-sided $p = 0.21$; Appendix~\ref{app:experts}).
The joint form is not new: one public framework used it until it switched to per-expert orthogonalization~\citep{xtuner1582}, and joint orthogonalization of stacked matrices across layers has been proposed~\citep{zhang2026teon} and criticized~\citep{tang2026tuon}.
It is a different optimizer, not a fix of per-expert Muon.

\section{Consequences for architecture search}
\label{sec:consequences}

\paragraph{A false architectural effect.}
An orthogonalization failure made our search conclude, falsely, that KDA needs its decay lower bound.
Every divergence of the unbounded variant in an instrumented run came right after such a failure, and the runs without one trained normally (Figure~\ref{fig:runs}c).
Had we not instrumented the optimizer, the search would have reported that the decay lower bound of Kimi K3 is required for stable training.

In the controlled study, a key-projection block diverged in the orthogonalization at step 93, and the loss was non-finite from the next step on.
The screen run was not instrumented, but its loss became non-finite at almost the same step.
Without such an event, the rerun in the search reached 3.3266 and the guarded run 3.3280, against 3.3287 for the bounded variant in the same setting.

The mathematics of the layer agrees, in exact arithmetic: with $\ell_2$-normalized keys and a write strength $\beta\in[0,2]$, the transition $I-\beta kk^\top$ of a delta-rule step has its eigenvalues in $[-1,1]$~\citep{grazzi2025negative,siems2025deltaproduct}.
Hence a step grows each column of the state by at most $\beta$ times its value entry, for every decay in $[0,1]$ (\lnm{delta_column_bound}).
The bound is therefore not needed to keep the state from blowing up.
In the trained bounded model, only a small fraction of the decay channels sit at the bound.

\paragraph{A missing cell and silent corruption.}
In our factorial over mixers and residual schemes, the cell that combines KDA, Block Attention Residuals and GatedNorm diverged at step 322.
With the guard it trained normally and was among the better cells.
Silent corruption, in contrast, had little effect on the loss: the KDA run with Block Attention Residuals and a $10^{23}$ key block reached 3.2923, its guarded rerun 3.2940.
Silent corruption matters for other reasons: a frozen head biases any analysis of the trained weights, and a later overflow can end the run.

\paragraph{A checklist.}
Five checks catch such failures; Appendix~\ref{app:study} gives each in full, with its costs, bounds and Lean statements.
\begin{enumerate}
\item Log orthogonalization failures: in exact arithmetic no entry of the final iterate exceeds 1, so a flagged block is a floating-point failure, and the check is cheap.
\item Audit the final weights: bounded updates bound how far the weights can move~\citep{bernstein2024modular,chen2025muonconstraint,glentis2026muongs}, so a block that has moved farther than Muon's exact updates allow is a floating-point failure.
\item Before attributing a divergence to an architecture, rerun it with a more precise orthogonalization.
\item Prefer full-matrix Muon unless per-head updates are known to help; under standard per-matrix Muon experts remain separate blocks, so fine-grained mixtures of experts need item~5 in any case.
\item If per-head or small expert blocks are kept, widen the margin: a 2\% safety margin or an fp16 iteration removed the failure in our runs.
\end{enumerate}

\section{Related work}
\label{sec:related_work}

\paragraph{Muon and its numerics.}
Muon~\citep{jordan2024muon} has been scaled to large language models~\citep{liu2025muonscalable,kimik2}, and Polar Express~\citep{amsel2025polar}, Chebyshev-type schemes~\citep{grishina2025chebyshev} and polynomial circuits~\citep{du2026polarswitch} optimize its polynomial iteration.
Others analyze the inexact update~\citep{shulgin2025inexact,muon2026error}, Muon with quantized states~\citep{tang2025fpquant} and the accuracy it needs~\citep{huang2026howmuch}.
Rounding beyond the design bounds is known and designed around: Polar Switch constrains its coefficients for half-precision rounding, an NVFP4 recipe stabilizes its iterations, and Gram Newton--Schulz restarts its fp16 iteration~\citep{du2026polarswitch,ding2026fp4,amsel2026dion3,zhang2026gramns}.
Polar Express guards against rounding with its safety factor, which its authors call necessary in bf16~\citep{amsel2025polar,amsel2025polarexpresscode}; we add that the default 1\% margin did not cover small blocks in our runs, while 2--5\% did.

\paragraph{Failures of the iteration.}
The Step 3.5 Flash report traced rare loss spikes to outliers of the bf16 Polar Express iteration and removed them with an fp16 iteration~\citep{step35flash}, as a torchtitan pull request also proposes~\citep{torchtitan5858}.
We locate such failures in small per-head and expert blocks, explain them by cancellation near the design edges, and show that they can stay silent.
Other non-finite outputs come from the normalization before the iteration or appear under sharding~\citep{xllm44,deepspeed8533,moonlight27}, and \citet{magakyan2026spectral} project an incomplete orthogonalization of small singular values at frontier scale, whereas ours is a divergence of large ones.
Damping routed-expert updates tames loss spikes in mixtures of experts trained with Muon-type optimizers~\citep{fujitake2026energycal}.
Small blocks also arise for efficiency, as per-device shards~\citep{khaled2025muonbp} or small tiles of each matrix~\citep{tang2026himuon}; such blocks deserve the same check.

\paragraph{Weight growth and silent failures.}
Muon's update is steepest descent under an operator norm~\citep{bernstein2024modular,bernstein2024oldoptimizer}, and with decoupled weight decay it keeps the spectral norm of the weights in a ball~\citep{chen2025muonconstraint,newhouse2025lipschitz}.
\citet{li2026isotropy} caps the top singular direction of each update so that one bf16 query and key head does not nearly diverge, a failure of norm growth rather than of the iteration; Musec clips large singular values~\citep{liu2026musec}.
In bf16 transformers, training collapse has also been traced to biased rounding errors in attention~\citep{qiu2025lowprecision} and to a runaway of the query--key channel of single heads~\citep{xie2026qkchannel}.
The Step 3.5 Flash report also describes experts whose activations grew while the loss barely changed~\citep{step35flash}; our silent failures differ in cause and place, since one diverged orthogonalization blows up a block in a single update.
Low precision fails silently elsewhere too, as when bf16 rounding discards most policy updates in reinforcement learning~\citep{gao2026bf16rl}.

\paragraph{Hybrid linear attention and automated research.}
Recent hybrids combine state-space or delta-rule linear attention with a few softmax layers~\citep{lieber2024jamba,ren2025samba,nemotronh,yang2024deltanet,yang2024gdn,kimilinear,kimik3,qwen38next}.
Agents now run experiments, write papers or train models on their own~\citep{lu2024aiscientist,yamada2025aiscientistv2,karpathy2026autoresearch}, and their failures are easier to see in their logs and code than in their papers~\citep{luo2025pitfalls}.
Our case adds a hazard: an optimizer's numerical failure can pose as an architectural effect unless the agent instruments its tools.
Supplement~\ref{app:related} gives the full discussion.

\section{Limitations}
\label{sec:limitations}

Our evidence has five limits; Supplement~\ref{app:limits} gives them in full.
\begin{itemize}
\item \textbf{Scale.} We test two sizes of a KDA hybrid, with 94M and 226M non-embedding parameters, on one data set, with a few seeds per condition and a shortened schedule at the larger size.
\item \textbf{Architectures.} Failures of query and key blocks occurred only in KDA hybrids, and no pretrained model with KDA was available to us. In nine pretrained models without KDA or small experts, no tested block diverged, although the largest bf16 overshoot used 77\% of the margin.
\item \textbf{Causes.} We do not know why KDA's query and key momenta concentrate on a few head dimensions, nor why, in the runs that orthogonalized every expert block on its own, only the output blocks of experts failed. Two pre-registered predictions about these causes failed in pretrained models: coherence did not predict a block's overshoot, and in Gemma~4~\citep{gemmateam2026gemma4} output blocks did not overshoot more than input blocks (Appendix~\ref{app:predictions}).
\item \textbf{Rates.} The expert-block rates of the search combine runs that differ in other components, and all failure rates depend on the configuration and the learning rate.
\item \textbf{Proofs.} Our Lean proofs are about exact arithmetic; the rounding model that links them to bf16 is an assumption, and IEEE rounding itself is not formalized.
\end{itemize}

\section{Conclusion}
\label{sec:conclusion}
Muon's bf16 orthogonalization can fail silently on small blocks, and such failures can pose as architectural effects.
Near the upper edges of the early design intervals the polynomial's terms cancel, so a 1\% margin does not always cover bf16 rounding, and one overshoot then runs away.
Per-head blocks of KDA's normalized queries and keys failed, and so did small experts, which stay separate matrices under standard per-matrix Muon.
Full-matrix Muon removed the failure from attention heads but cannot reach experts, while more precision or more margin removed it from both in our runs.
Three checks guard against such false conclusions: logging flagged blocks, auditing the trained weights, and rerunning a divergence with a more precise orthogonalization before blaming the architecture.

\section*{Reproducibility statement}
We will release the code with the paper: the model, Muon with Polar Express and the per-head split, the guard, the conditioning probes, the replay and the stress tests.
We will also release the run specifications of every round, the per-run configurations, metrics and summaries, and the figure scripts.
Each controlled-study round is one command, for example \texttt{python -m archsearch.run\_batch -{}-spec search/r9\_muon.json -{}-out results/r9}.
The replay of a saved update is \texttt{python -m archsearch.ns\_stress -{}-skip\_synthetic -{}-rotations 200 -{}-sided 200 -{}-dtypes bf16,fp16,fp32}, with the saved update passed as \texttt{-{}-dump}.

All runs used two nodes of the same type, each with eight A100 80GB GPUs, and PyTorch~2.10~\citep{paszke2019pytorch,ansel2024pytorch2}.
Our training code uses flash-linear-attention~\citep{yang2024fla} for its linear-attention layers, and the tests on pretrained blocks used Hugging Face Transformers~5.23~\citep{wolf2020transformers}.
The Lean 4 formalization of Appendix~\ref{app:lean} is in \texttt{lean/} (Lean 4.35, Mathlib 4.35) and builds with \texttt{lake build}.

\bibliography{references,muon_extra}

\providecommand{\noopsort}[1]{}
\begin{thebibliography}{113}
\providecommand{\natexlab}[1]{#1}
\providecommand{\url}[1]{\texttt{#1}}
\expandafter\ifx\csname urlstyle\endcsname\relax
  \providecommand{\doi}[1]{doi: #1}\else
  \providecommand{\doi}{doi: \begingroup \urlstyle{rm}\Url}\fi

\bibitem[Abtahizadeh et~al.(2026)Abtahizadeh, Aghamelu, Ahmed, et~al.]{abtahizadeh2026muse}
Arash~Ebrahim Abtahizadeh, Muna Aghamelu, Adil Ahmed, et~al.
\newblock {Muse Glimmer 30B}: An on-device agentic model.
\newblock \emph{arXiv preprint arXiv:2610.24628}, 2026.

\bibitem[{AditSom-IFM}(2026)]{xllm44}
{AditSom-IFM}.
\newblock fix(muon): {Newton-Schulz} returns {NaN} for small momenta (scale underflow).
\newblock ifm-ai/xllm pull request \#44, 2026.
\newblock URL \url{https://github.com/ifm-ai/xllm/pull/44}.

\bibitem[{airlsyn}(2025)]{moonlight27}
{airlsyn}.
\newblock zeropower\_via\_newtonschulz5 will get -inf value when using torch {FSDP}.
\newblock \mbox{MoonshotAI/Moonlight} issue \#27, 2025.
\newblock URL \url{https://github.com/MoonshotAI/Moonlight/issues/27}.

\bibitem[{alanhuangyoo}(2026)]{deepspeed8384}
{alanhuangyoo}.
\newblock {[muon]} per-head {Newton-Schulz} for attention projections.
\newblock deepspeedai/DeepSpeed pull request \#8384 (merged 17 September 2026), 2026.
\newblock URL \url{https://github.com/deepspeedai/DeepSpeed/pull/8384}.

\bibitem[{ammkrn}(2020)]{nanoda2020}
{ammkrn}.
\newblock {nanoda\_lib}: Library implementing type inference/checking functionality based on the {L}ean theorem prover.
\newblock GitHub repository, 2020.
\newblock URL \url{https://github.com/ammkrn/nanoda_lib}.
\newblock Accessed November 2026.

\bibitem[Amsel(2025)]{amsel2025polarexpresscode}
Noah Amsel.
\newblock {PolarExpress}: reference implementation of {Polar Express}.
\newblock GitHub repository NoahAmsel/PolarExpress (README and polar\_express.py), 2025.
\newblock URL \url{https://github.com/NoahAmsel/PolarExpress}.

\bibitem[Amsel et~al.(2026{\natexlab{a}})Amsel, Persson, Musco, and Gower]{amsel2025polar}
Noah Amsel, David Persson, Christopher Musco, and Robert~M. Gower.
\newblock The {Polar Express}: Optimal matrix sign methods and their application to the {Muon} algorithm.
\newblock In \emph{International Conference on Learning Representations (ICLR)}, 2026{\natexlab{a}}.

\bibitem[Amsel et~al.(2026{\natexlab{b}})Amsel, Zhang, Ahn, Naeimi, Feng, Chen, Dao, and Langford]{amsel2026dion3}
Noah Amsel, Jack Zhang, Kwangjun Ahn, Ali Naeimi, Austin Feng, Berlin Chen, Tri Dao, and John Langford.
\newblock {Dion3}: Full-stack orthogonal updates.
\newblock \emph{arXiv preprint arXiv:2608.11612}, 2026{\natexlab{b}}.

\bibitem[Ansel et~al.(2024)Ansel, Yang, He, Gimelshein, Jain, Voznesensky, et~al.]{ansel2024pytorch2}
Jason Ansel, Edward Yang, Horace He, Natalia Gimelshein, Animesh Jain, Michael Voznesensky, et~al.
\newblock {PyTorch} 2: Faster machine learning through dynamic {Python} bytecode transformation and graph compilation.
\newblock In \emph{29th ACM International Conference on Architectural Support for Programming Languages and Operating Systems, Volume 2 (ASPLOS '24)}. ACM, 2024.
\newblock \doi{10.1145/3620665.3640366}.

\bibitem[Arora et~al.(2019)Arora, Li, and Lyu]{arora2019autorate}
Sanjeev Arora, Zhiyuan Li, and Kaifeng Lyu.
\newblock Theoretical analysis of auto rate-tuning by batch normalization.
\newblock In \emph{International Conference on Learning Representations (ICLR)}, 2019.

\bibitem[Ashkboos et~al.(2025)Ashkboos, Nikdan, Tabesh, Castro, Hoefler, and Alistarh]{ashkboos2025halo}
Saleh Ashkboos, Mahdi Nikdan, Soroush Tabesh, Roberto~L. Castro, Torsten Hoefler, and Dan Alistarh.
\newblock {HALO}: {Hadamard}-assisted lower-precision optimization for {LLMs}.
\newblock \emph{arXiv preprint arXiv:2501.02625}, 2025.

\bibitem[Bernstein(2025)]{bernstein2025modulans}
Jeremy Bernstein.
\newblock {Newton-Schulz}.
\newblock Modula documentation, GitHub repository modula-systems/modula, docs/source/algorithms/newton-schulz.rst, 2025.
\newblock URL \url{https://github.com/modula-systems/modula/blob/main/docs/source/algorithms/newton-schulz.rst}.

\bibitem[Bernstein \& Newhouse(2024{\natexlab{a}})Bernstein and Newhouse]{bernstein2024modular}
Jeremy Bernstein and Laker Newhouse.
\newblock Modular duality in deep learning.
\newblock \emph{arXiv preprint arXiv:2410.21265}, 2024{\natexlab{a}}.

\bibitem[Bernstein \& Newhouse(2024{\natexlab{b}})Bernstein and Newhouse]{bernstein2024oldoptimizer}
Jeremy Bernstein and Laker Newhouse.
\newblock Old optimizer, new norm: An anthology.
\newblock \emph{arXiv preprint arXiv:2409.20325}, 2024{\natexlab{b}}.

\bibitem[Bhola \& Duraisamy(2024)Bhola and Duraisamy]{bhola2024rounding}
Sahil Bhola and Karthik Duraisamy.
\newblock Bias- and variance-aware probabilistic rounding error analysis for floating-point arithmetic.
\newblock \emph{arXiv preprint arXiv:2404.12556}, 2024.

\bibitem[Bj{\"o}rck \& Bowie(1971)Bj{\"o}rck and Bowie]{bjorck1971orthogonal}
{\AA}ke Bj{\"o}rck and C.~Bowie.
\newblock An iterative algorithm for computing the best estimate of an orthogonal matrix.
\newblock \emph{SIAM Journal on Numerical Analysis}, 8\penalty0 (2):\penalty0 358--364, 1971.

\bibitem[Chee et~al.(2023)Chee, Cai, Kuleshov, and Sa]{chee2023quip}
Jerry Chee, Yaohui Cai, Volodymyr Kuleshov, and Christopher~De Sa.
\newblock {QuIP}: 2-bit quantization of large language models with guarantees.
\newblock \emph{arXiv preprint arXiv:2307.13304}, 2023.

\bibitem[Chen et~al.(2025)Chen, Li, and Liu]{chen2025muonconstraint}
Lizhang Chen, Jonathan Li, and Qiang Liu.
\newblock {Muon} optimizes under spectral norm constraints.
\newblock \emph{arXiv preprint arXiv:2506.15054}, 2025.

\bibitem[Chen et~al.(2026)Chen, Zhang, and Zhang]{chen2026prepatch}
Peter Chen, Ni~Zhang, and Siyuan Zhang.
\newblock Patching the protocol: {A} taxonomy of pre-registration repairs in {LLM}-proposer experiments.
\newblock \emph{arXiv preprint arXiv:2611.04338}, 2026.

\bibitem[{CyCle1024}(2026)]{xtuner1582}
{CyCle1024}.
\newblock {[Fix]} {Muon} optimizer per-expert orthogonalization for {MoE} models.
\newblock InternLM/xtuner pull request \#1582 (merged 29 March 2026), 2026.
\newblock URL \url{https://github.com/InternLM/xtuner/pull/1582}.

\bibitem[Dai et~al.(2024)Dai, Deng, Zhao, Xu, Gao, Chen, Li, Zeng, Yu, Wu, Xie, Li, Huang, Luo, Ruan, Sui, and Liang]{dai2024deepseekmoe}
Damai Dai, Chengqi Deng, Chenggang Zhao, R.X. Xu, Huazuo Gao, Deli Chen, Jiashi Li, Wangding Zeng, Xingkai Yu, Y.~Wu, Zhenda Xie, Y.K. Li, Panpan Huang, Fuli Luo, Chong Ruan, Zhifang Sui, and Wenfeng Liang.
\newblock {DeepSeekMoE}: Towards ultimate expert specialization in mixture-of-experts language models.
\newblock In \emph{Annual Meeting of the Association for Computational Linguistics (ACL)}, pp.\  1280--1297, 2024.

\bibitem[de~Moura \& Ullrich(2021)de~Moura and Ullrich]{moura2021lean4}
Leonardo de~Moura and Sebastian Ullrich.
\newblock The {L}ean 4 theorem prover and programming language.
\newblock In \emph{Automated Deduction -- CADE 28}, pp.\  625--635, 2021.

\bibitem[DeepSeek-AI et~al.(2024)DeepSeek-AI, Liu, Feng, Wang, Wang, Liu, Zhao, Dengr, Ruan, Dai, Guo, Yang, Chen, Ji, Li, Lin, Luo, Hao, Chen, Li, Zhang, Xu, Yang, Zhang, Ding, Xin, Gao, Li, Qu, Cai, Liang, Guo, Ni, Li, Chen, Yuan, Qiu, Song, Dong, Gao, Guan, Wang, Zhang, Xu, Xia, Zhao, Zhang, Li, Wang, Zhang, Zhang, Tang, Li, Tian, Huang, Wang, Zhang, Zhu, Chen, Du, Chen, Jin, Ge, Pan, Xu, Chen, Li, Lu, Zhou, Chen, Wu, Ye, Ma, Wang, Zhou, Yu, Zhou, Zheng, Wang, Pei, Yuan, Sun, Xiao, Zeng, An, Liu, Liang, Gao, Zhang, Li, Jin, Wang, Bi, Liu, Wang, Shen, Chen, Chen, Nie, Sun, Wang, Liu, Xie, Yu, Song, Zhou, Yang, Lu, Su, Wu, Li, Wei, Zhu, Xu, Huang, Li, Zhao, Sun, Li, Wang, Zheng, Zhang, Xiong, Zhao, He, Tang, Piao, Dong, Tan, Liu, Wang, Guo, Zhu, Wang, Zou, Zha, Ma, Yan, You, Liu, Ren, Ren, Sha, Fu, Huang, Zhang, Xie, Hao, Shao, Wen, Xu, Zhang, Li, Wang, Gu, Li, and Xie]{deepseekv2}
DeepSeek-AI, Aixin Liu, Bei Feng, Bin Wang, Bingxuan Wang, Bo~Liu, Chenggang Zhao, Chengqi Dengr, Chong Ruan, Damai Dai, Daya Guo, Dejian Yang, Deli Chen, Dongjie Ji, Erhang Li, Fangyun Lin, Fuli Luo, Guangbo Hao, Guanting Chen, Guowei Li, H.~Zhang, Hanwei Xu, Hao Yang, Haowei Zhang, Honghui Ding, Huajian Xin, Huazuo Gao, Hui Li, Hui Qu, J.~L. Cai, Jian Liang, Jianzhong Guo, Jiaqi Ni, Jiashi Li, Jin Chen, Jingyang Yuan, Junjie Qiu, Junxiao Song, Kai Dong, Kaige Gao, Kang Guan, Lean Wang, Lecong Zhang, Lei Xu, Leyi Xia, Liang Zhao, Liyue Zhang, Meng Li, Miaojun Wang, Mingchuan Zhang, Minghua Zhang, Minghui Tang, Mingming Li, Ning Tian, Panpan Huang, Peiyi Wang, Peng Zhang, Qihao Zhu, Qinyu Chen, Qiushi Du, R.~J. Chen, R.~L. Jin, Ruiqi Ge, Ruizhe Pan, Runxin Xu, Ruyi Chen, S.~S. Li, Shanghao Lu, Shangyan Zhou, Shanhuang Chen, Shaoqing Wu, Shengfeng Ye, Shirong Ma, Shiyu Wang, Shuang Zhou, Shuiping Yu, Shunfeng Zhou, Size Zheng, T.~Wang, Tian Pei, Tian Yuan, Tianyu Sun, W.~L. Xiao, Wangding Zeng, Wei An, Wen Liu, Wenfeng Liang, Wenjun Gao, Wentao Zhang, X.~Q. Li, Xiangyue Jin, Xianzu Wang, Xiao Bi, Xiaodong Liu, Xiaohan Wang, Xiaojin Shen, Xiaokang Chen, Xiaosha Chen, Xiaotao Nie, Xiaowen Sun, Xiaoxiang Wang, Xin Liu, Xin Xie, Xingkai Yu, Xinnan Song, Xinyi Zhou, Xinyu Yang, Xuan Lu, Xuecheng Su, Y.~Wu, Y.~K. Li, Y.~X. Wei, Y.~X. Zhu, Yanhong Xu, Yanping Huang, Yao Li, Yao Zhao, Yaofeng Sun, Yaohui Li, Yaohui Wang, Yi~Zheng, Yichao Zhang, Yiliang Xiong, Yilong Zhao, Ying He, Ying Tang, Yishi Piao, Yixin Dong, Yixuan Tan, Yiyuan Liu, Yongji Wang, Yongqiang Guo, Yuchen Zhu, Yuduan Wang, Yuheng Zou, Yukun Zha, Yunxian Ma, Yuting Yan, Yuxiang You, Yuxuan Liu, Z.~Z. Ren, Zehui Ren, Zhangli Sha, Zhe Fu, Zhen Huang, Zhen Zhang, Zhenda Xie, Zhewen Hao, Zhihong Shao, Zhiniu Wen, Zhipeng Xu, Zhongyu Zhang, Zhuoshu Li, Zihan Wang, Zihui Gu, Zilin Li, and Ziwei Xie.
\newblock {DeepSeek-V2}: {A} strong, economical, and efficient mixture-of-experts language model.
\newblock \emph{arXiv preprint arXiv:2405.04434}, 2024.

\bibitem[Ding et~al.(2026)Ding, Ma, Tong, Xing, Wang, and Li]{ding2026fp4}
Siyu Ding, Mingchuan Ma, Jiabo Tong, Xingrun Xing, Ziming Wang, and Guoqi Li.
\newblock Full-stack {FP4}: Stable {LLM} pretraining with quantized projections, optimizers, and attention.
\newblock \emph{arXiv preprint arXiv:2607.04422}, 2026.

\bibitem[Do et~al.(2026)Do, Dereich, and Jentzen]{muon2026error}
Thang Do, Steffen Dereich, and Arnulf Jentzen.
\newblock On {MUON} optimization: From non-convergence to an error analysis with {Polar Express} and the {Newton-Schulz} polynomial from implementations.
\newblock \emph{arXiv preprint arXiv:2608.04607}, 2026.

\bibitem[Drineas et~al.(2011)Drineas, Magdon-Ismail, Mahoney, and Woodruff]{drineas2012coherence}
Petros Drineas, Malik Magdon-Ismail, Michael~W. Mahoney, and David~P. Woodruff.
\newblock Fast approximation of matrix coherence and statistical leverage.
\newblock \emph{arXiv preprint arXiv:1109.3843}, 2011.

\bibitem[Du \& Su(2026)Du and Su]{du2026polarswitch}
Zhehang Du and Weijie Su.
\newblock {Polar Switch}: Fast {Muon} orthogonalization with polynomial circuits.
\newblock \emph{arXiv preprint arXiv:2610.26742}, 2026.

\bibitem[Elango et~al.(2026)Elango, Bhatia, Waleffe, Shafipour, Asida, Khattar, et~al.]{elango2026latentmoe}
Venmugil Elango, Nidhi Bhatia, Roger Waleffe, Rasoul Shafipour, Tomer Asida, Abhinav Khattar, et~al.
\newblock {LatentMoE}: Toward optimal accuracy per {FLOP} and parameter in mixture of experts.
\newblock \emph{arXiv preprint arXiv:2601.18089}, 2026.

\bibitem[Fan et~al.(2026)Fan, Liu, Hong, Kompella, and Liu]{fan2026pion}
Chongyu Fan, Gaowen Liu, Mingyi Hong, Ramana~Rao Kompella, and Sijia Liu.
\newblock Rethinking {Muon} beyond pretraining: Spectral failures and high-pass remedies for {VLA} and {RLVR}.
\newblock \emph{arXiv preprint arXiv:2605.19282}, 2026.

\bibitem[{felipemello1}(2026)]{torchtitan5858}
{felipemello1}.
\newblock {[DistMuon]} float16 {Newton-Schulz} iteration by default (ns\_dtype).
\newblock pytorch/torchtitan pull request \#5858, 2026.
\newblock URL \url{https://github.com/pytorch/torchtitan/pull/5858}.

\bibitem[Fujitake(2026)]{fujitake2026energycal}
Masato Fujitake.
\newblock {EnergyCal}: Taming loss spikes in {Muon}-family optimizers for sparse {MoE} training.
\newblock \emph{arXiv preprint arXiv:2610.37062}, 2026.

\bibitem[Gao \& Gao(2026)Gao and Gao]{gao2026bf16rl}
Andrew Gao and William Gao.
\newblock bf16 rounding silently discards most {RL} policy updates: A hidden training-inference mismatch and an unbiased one-line fix.
\newblock \emph{arXiv preprint arXiv:2610.41073}, 2026.

\bibitem[{Gemma Team} et~al.(2025){Gemma Team}, Kamath, Ferret, Pathak, Vieillard, Merhej, et~al.]{gemmateam2025gemma3}
{Gemma Team}, Aishwarya Kamath, Johan Ferret, Shreya Pathak, Nino Vieillard, Ramona Merhej, et~al.
\newblock {Gemma 3} technical report.
\newblock \emph{arXiv preprint arXiv:2503.19786}, 2025.

\bibitem[{Gemma Team} et~al.(2026){Gemma Team}, {El Abd}, Aggarwal, Algayres, Andreev, Bachem, et~al.]{gemmateam2026gemma4}
{Gemma Team}, Sherif {El Abd}, Vaibhav Aggarwal, Robin Algayres, Alek Andreev, Olivier Bachem, et~al.
\newblock {Gemma 4} technical report.
\newblock \emph{arXiv preprint arXiv:2607.02770}, 2026.

\bibitem[George et~al.(2026{\natexlab{a}})George, Adkisson, and Anandkumar]{george2026floatlib}
Robert~Joseph George, Will Adkisson, and Anima Anandkumar.
\newblock {FloatLib}: Verified floating-point arithmetic in {Lean}.
\newblock \emph{arXiv preprint arXiv:2609.19352}, 2026{\natexlab{a}}.

\bibitem[George et~al.(2026{\natexlab{b}})George, Cruden, Adkisson, Zhong, Zhang, and Anandkumar]{george2026torchlean}
Robert~Joseph George, Jennifer Cruden, Will Adkisson, Xiangru Zhong, Huan Zhang, and Anima Anandkumar.
\newblock {TorchLean}: Formalizing neural networks in {Lean}.
\newblock \emph{arXiv preprint arXiv:2602.22631}, 2026{\natexlab{b}}.

\bibitem[Glentis et~al.(2026)Glentis, Li, and Hong]{glentis2026muongs}
Athanasios Glentis, Dawei Li, and Mingyi Hong.
\newblock {MuonGS}: Pretraining {LLMs} with relaxed weight-norm control.
\newblock \emph{arXiv preprint arXiv:2610.37647}, 2026.

\bibitem[Grazzi et~al.(2024)Grazzi, Siems, Zela, Franke, Hutter, and Pontil]{grazzi2025negative}
Riccardo Grazzi, Julien Siems, Arber Zela, J{\"o}rg K.~H. Franke, Frank Hutter, and Massimiliano Pontil.
\newblock Unlocking state-tracking in linear {RNNs} through negative eigenvalues.
\newblock \emph{arXiv preprint arXiv:2411.12537}, 2024.

\bibitem[Grishina et~al.(2025)Grishina, Smirnov, and Rakhuba]{grishina2025chebyshev}
Ekaterina Grishina, Matvey Smirnov, and Maxim Rakhuba.
\newblock Accelerating {Newton-Schulz} iteration for orthogonalization via {Chebyshev}-type polynomials.
\newblock \emph{arXiv preprint arXiv:2506.10935}, 2025.

\bibitem[Henry et~al.(2020)Henry, Dachapally, Pawar, and Chen]{henry2020qknorm}
Alex Henry, Prudhvi~Raj Dachapally, Shubham Pawar, and Yuxuan Chen.
\newblock Query-key normalization for {Transformers}.
\newblock In \emph{Findings of the Association for Computational Linguistics: EMNLP 2020}, 2020.

\bibitem[Heo et~al.(2020)Heo, Chun, Oh, Han, Yun, Kim, Uh, and Ha]{heo2021adamp}
Byeongho Heo, Sanghyuk Chun, Seong~Joon Oh, Dongyoon Han, Sangdoo Yun, Gyuwan Kim, Youngjung Uh, and Jung-Woo Ha.
\newblock {AdamP}: Slowing down the slowdown for momentum optimizers on scale-invariant weights.
\newblock \emph{arXiv preprint arXiv:2006.08217}, 2020.

\bibitem[Hernanz(2026)]{hernanz2026firstmoe}
Marcos Hernanz.
\newblock {Muon} makes the first mixture-of-experts layer harder to balance.
\newblock \emph{arXiv preprint arXiv:2610.37914}, 2026.

\bibitem[Higham(2002)]{higham2002accuracy}
Nicholas~J. Higham.
\newblock \emph{Accuracy and Stability of Numerical Algorithms}.
\newblock SIAM, second edition, 2002.
\newblock \doi{10.1137/1.9780898718027}.

\bibitem[Higham(2008)]{higham2008functions}
Nicholas~J. Higham.
\newblock \emph{Functions of Matrices: Theory and Computation}.
\newblock SIAM, Philadelphia, 2008.
\newblock \doi{10.1137/1.9780898717778}.

\bibitem[Higham \& Mary(2019)Higham and Mary]{higham2019probabilistic}
Nicholas~J. Higham and Theo Mary.
\newblock A new approach to probabilistic rounding error analysis.
\newblock \emph{SIAM Journal on Scientific Computing}, 41\penalty0 (5):\penalty0 A2815--A2835, 2019.
\newblock \doi{10.1137/18M1226312}.

\bibitem[Huang et~al.(2026)Huang, Li, Kong, Wang, Jiao, et~al.]{step35flash}
Ailin Huang, Ang Li, Aobo Kong, Bin Wang, Binxing Jiao, et~al.
\newblock {Step 3.5 Flash}: Open frontier-level intelligence with {11B} active parameters.
\newblock \emph{arXiv preprint arXiv:2602.10604}, 2026.

\bibitem[Huang(2026)]{huang2026howmuch}
Hua Huang.
\newblock How much orthogonalization does {Muon} need?
\newblock \emph{arXiv preprint arXiv:2606.00371}, 2026.

\bibitem[Jiang et~al.(2023)Jiang, Sablayrolles, Mensch, Bamford, Chaplot, de~las Casas, et~al.]{jiang2023mistral}
Albert~Q. Jiang, Alexandre Sablayrolles, Arthur Mensch, Chris Bamford, Devendra~Singh Chaplot, Diego de~las Casas, et~al.
\newblock {Mistral 7B}.
\newblock \emph{arXiv preprint arXiv:2310.06825}, 2023.

\bibitem[Jordan et~al.(2024)Jordan, Jin, Boza, Jiacheng, Cesista, Newhouse, and Bernstein]{jordan2024muon}
Keller Jordan, Yuchen Jin, Vlado Boza, You Jiacheng, Franz Cesista, Laker Newhouse, and Jeremy Bernstein.
\newblock {Muon}: An optimizer for hidden layers in neural networks.
\newblock Blog post, 2024.
\newblock URL \url{https://kellerjordan.github.io/posts/muon/}.

\bibitem[Kalamkar et~al.(2019)Kalamkar, Mudigere, Mellempudi, Das, Banerjee, Avancha, Vooturi, Jammalamadaka, Huang, Yuen, Yang, Park, Heinecke, Georganas, Srinivasan, Kundu, Smelyanskiy, Kaul, and Dubey]{kalamkar2019bf16}
Dhiraj Kalamkar, Dheevatsa Mudigere, Naveen Mellempudi, Dipankar Das, Kunal Banerjee, Sasikanth Avancha, Dharma~Teja Vooturi, Nataraj Jammalamadaka, Jianyu Huang, Hector Yuen, Jiyan Yang, Jongsoo Park, Alexander Heinecke, Evangelos Georganas, Sudarshan Srinivasan, Abhisek Kundu, Misha Smelyanskiy, Bharat Kaul, and Pradeep Dubey.
\newblock A study of {BFLOAT16} for deep learning training.
\newblock \emph{arXiv preprint arXiv:1905.12322}, 2019.

\bibitem[Karpathy(2026)]{karpathy2026autoresearch}
Andrej Karpathy.
\newblock autoresearch: {AI} agents running research on single-{GPU} nanochat training automatically.
\newblock GitHub repository \texttt{karpathy/autoresearch}, 2026.

\bibitem[Kazemnejad et~al.(2023)Kazemnejad, Padhi, Ramamurthy, Das, and Reddy]{kazemnejad2023nope}
Amirhossein Kazemnejad, Inkit Padhi, Karthikeyan~Natesan Ramamurthy, Payel Das, and Siva Reddy.
\newblock The impact of positional encoding on length generalization in transformers.
\newblock In \emph{Advances in Neural Information Processing Systems (NeurIPS)}, 2023.

\bibitem[Khaled et~al.(2025)Khaled, Ozkara, Yu, et~al.]{khaled2025muonbp}
Ahmed Khaled, Kaan Ozkara, Tao Yu, et~al.
\newblock {MuonBP}: Faster {Muon} via block-periodic orthogonalization.
\newblock \emph{arXiv preprint arXiv:2510.16981}, 2025.

\bibitem[Kim et~al.(2026)Kim, Khodamoradi, Vasireddy, Denolf, and Park]{kim2026adahop}
Seonggon Kim, Alireza Khodamoradi, Pranathi Vasireddy, Kristof Denolf, and Eunhyeok Park.
\newblock {AdaHOP}: Fast and accurate low-precision training via outlier-pattern-aware rotation.
\newblock \emph{arXiv preprint arXiv:2604.02525}, 2026.

\bibitem[{Kimi Team}(2025)]{kimik2}
{Kimi Team}.
\newblock {Kimi K2}: Open agentic intelligence.
\newblock \emph{arXiv preprint arXiv:2507.20534}, 2025.

\bibitem[{Kimi Team}(2026)]{kimik3}
{Kimi Team}.
\newblock {Kimi K3}: Open frontier intelligence.
\newblock \emph{arXiv preprint arXiv:2607.24653}, 2026.

\bibitem[{Kimi Team} et~al.(2025){Kimi Team}, Zhang, Lin, Yao, Hu, Meng, Liu, Men, Yang, Li, Li, Lu, Liu, Chen, Xu, Yu, Wang, Fan, Zhong, Yuan, Zhang, Zhang, Liu, Wang, Fang, He, Liu, Li, Su, Qiu, Pang, Yan, Jiang, Huang, Yin, You, Wei, Wang, Hong, Chen, Chen, Wang, Zheng, Wang, Liu, Dong, Zhang, Pan, Wu, Wu, Guan, Tao, Fu, Xu, Wang, Lai, Wu, Zhou, Yang, and Du]{kimilinear}
{Kimi Team}, Yu~Zhang, Zongyu Lin, Xingcheng Yao, Jiaxi Hu, Fanqing Meng, Chengyin Liu, Xin Men, Songlin Yang, Zhiyuan Li, Wentao Li, Enzhe Lu, Weizhou Liu, Yanru Chen, Weixin Xu, Longhui Yu, Yejie Wang, Yu~Fan, Longguang Zhong, Enming Yuan, Dehao Zhang, Yizhi Zhang, T.~Y. Liu, Haiming Wang, Shengjun Fang, Weiran He, Shaowei Liu, Yiwei Li, Jianlin Su, Jiezhong Qiu, Bo~Pang, Junjie Yan, Zhejun Jiang, Weixiao Huang, Bohong Yin, Jiacheng You, Chu Wei, Zhengtao Wang, Chao Hong, Yutian Chen, Guanduo Chen, Yucheng Wang, Huabin Zheng, Feng Wang, Yibo Liu, Mengnan Dong, Zheng Zhang, Siyuan Pan, Wenhao Wu, Yuhao Wu, Longyu Guan, Jiawen Tao, Guohong Fu, Xinran Xu, Yuzhi Wang, Guokun Lai, Yuxin Wu, Xinyu Zhou, Zhilin Yang, and Yulun Du.
\newblock {Kimi Linear}: An expressive, efficient attention architecture.
\newblock \emph{arXiv preprint arXiv:2510.26692}, 2025.

\bibitem[{Kimi Team} et~al.(2026){Kimi Team}, Chen, Zhang, et~al.]{chen2026attnres}
{Kimi Team}, Guangyu Chen, Yu~Zhang, et~al.
\newblock {Attention Residuals}.
\newblock \emph{arXiv preprint arXiv:2603.15031}, 2026.

\bibitem[Koonce(2026)]{koonce2026lean4mlir}
Brett Koonce.
\newblock lean4-mlir: {Lean} specification of neural architectures with verified {GPU} codegen.
\newblock GitHub repository brettkoonce/lean4-mlir, LeanMlir/Proofs/Foundation/Muon/NewtonSchulz.lean, 2026.
\newblock URL \url{https://github.com/brettkoonce/lean4-mlir}.

\bibitem[Kovarik(1970)]{kovarik1970orthonormality}
Z.~Kovarik.
\newblock Some iterative methods for improving orthonormality.
\newblock \emph{SIAM Journal on Numerical Analysis}, 7\penalty0 (3):\penalty0 386--389, 1970.

\bibitem[Langlois \& Louvet(2006)Langlois and Louvet]{langlois2006horner}
Philippe Langlois and Nicolas Louvet.
\newblock Faithful polynomial evaluation with compensated {Horner} algorithm.
\newblock \emph{arXiv preprint arXiv:cs/0610122}, 2006.

\bibitem[{lean-dojo}(2026)]{torchlean2026muon}
{lean-dojo}.
\newblock {TorchLean}: {Muon} step certificates.
\newblock GitHub repository lean-dojo/TorchLean, TorchLean/NN/Optimizer/Muon/Certificates.lean, 2026.
\newblock URL \url{https://github.com/lean-dojo/TorchLean}.

\bibitem[{leanprover-community}(2026)]{rh2026lean}
{leanprover-community}.
\newblock {riemann-hypothesis}: {L}ean formalization of the {R}iemann {H}ypothesis ({A}lp{\"o}ge, 2026-11-20) being cleaned up by members of the {L}ean community.
\newblock GitHub repository, 2026.
\newblock URL \url{https://github.com/leanprover-community/riemann-hypothesis}.
\newblock Accessed November 2026.

\bibitem[{LemonBreezes}(2026)]{pufferlean2026}
{LemonBreezes}.
\newblock pufferlean: machine-checked {Lean} 4 model of {PufferLib}'s {RL} trainer.
\newblock GitHub repository LemonBreezes/pufferlean, Puffer/RL/MuonUpdateBound.lean, 2026.
\newblock URL \url{https://github.com/LemonBreezes/pufferlean}.

\bibitem[Li(2026)]{li2026isotropy}
Jiachun Li.
\newblock An isotropy-preserving spectral cap for {Muon}: Theory and three case studies.
\newblock \emph{arXiv preprint arXiv:2607.19771}, 2026.

\bibitem[Lieber et~al.(2024)Lieber, Lenz, Bata, Cohen, Osin, Dalmedigos, Safahi, Meirom, Belinkov, Shalev-Shwartz, Abend, Alon, Asida, Bergman, Glozman, Gokhman, Manevich, Ratner, Rozen, Shwartz, Zusman, and Shoham]{lieber2024jamba}
Opher Lieber, Barak Lenz, Hofit Bata, Gal Cohen, Jhonathan Osin, Itay Dalmedigos, Erez Safahi, Shaked Meirom, Yonatan Belinkov, Shai Shalev-Shwartz, Omri Abend, Raz Alon, Tomer Asida, Amir Bergman, Roman Glozman, Michael Gokhman, Avashalom Manevich, Nir Ratner, Noam Rozen, Erez Shwartz, Mor Zusman, and Yoav Shoham.
\newblock {Jamba}: A hybrid {Transformer}-{Mamba} language model.
\newblock \emph{arXiv preprint arXiv:2403.19887}, 2024.

\bibitem[Liu et~al.(2026{\natexlab{a}})Liu, Khandelwal, Subramanian, Jouault, Rastogi, Sad{\'e}, et~al.]{liu2026ministral}
Alexander~H. Liu, Kartik Khandelwal, Sandeep Subramanian, Victor Jouault, Abhinav Rastogi, Adrien Sad{\'e}, et~al.
\newblock {Ministral 3}.
\newblock \emph{arXiv preprint arXiv:2601.08584}, 2026{\natexlab{a}}.

\bibitem[Liu et~al.(2025)Liu, Su, Yao, et~al.]{liu2025muonscalable}
Jingyuan Liu, Jianlin Su, Xingcheng Yao, et~al.
\newblock {Muon} is scalable for {LLM} training.
\newblock \emph{arXiv preprint arXiv:2502.16982}, 2025.

\bibitem[Liu et~al.(2026{\natexlab{b}})Liu, Wang, and Luo]{liu2026musec}
Zhuanghua Liu, Menglian Wang, and Luo Luo.
\newblock {Musec}: {MomentUm SpEctral Clipping} for stable {Muon}-type training.
\newblock \emph{arXiv preprint arXiv:2609.11655}, 2026{\natexlab{b}}.

\bibitem[Loshchilov \& Hutter(2019)Loshchilov and Hutter]{loshchilov2019adamw}
Ilya Loshchilov and Frank Hutter.
\newblock Decoupled weight decay regularization.
\newblock In \emph{International Conference on Learning Representations}, 2019.
\newblock arXiv:1711.05101.

\bibitem[Lu et~al.(2024)Lu, Lu, Lange, Foerster, Clune, and Ha]{lu2024aiscientist}
Chris Lu, Cong Lu, Robert~Tjarko Lange, Jakob Foerster, Jeff Clune, and David Ha.
\newblock The {AI Scientist}: Towards fully automated open-ended scientific discovery.
\newblock \emph{arXiv preprint arXiv:2408.06292}, 2024.

\bibitem[Luo et~al.(2025)Luo, Kasirzadeh, and Shah]{luo2025pitfalls}
Ziming Luo, Atoosa Kasirzadeh, and Nihar~B. Shah.
\newblock The more you automate, the less you see: Hidden pitfalls of {AI} scientist systems.
\newblock \emph{arXiv preprint arXiv:2509.08713}, 2025.

\bibitem[Magakyan et~al.(2026)Magakyan, Parrilo, and Ozdaglar]{magakyan2026spectral}
Gagik Magakyan, Pablo Parrilo, and Asuman Ozdaglar.
\newblock Spectral scaling laws of {Muon}.
\newblock \emph{arXiv preprint arXiv:2606.04058}, 2026.

\bibitem[Micikevicius et~al.(2017)Micikevicius, Narang, Alben, Diamos, Elsen, Garcia, Ginsburg, Houston, Kuchaiev, Venkatesh, and Wu]{micikevicius2018mixed}
Paulius Micikevicius, Sharan Narang, Jonah Alben, Gregory Diamos, Erich Elsen, David Garcia, Boris Ginsburg, Michael Houston, Oleksii Kuchaiev, Ganesh Venkatesh, and Hao Wu.
\newblock Mixed precision training.
\newblock \emph{arXiv preprint arXiv:1710.03740}, 2017.

\bibitem[Nakatsukasa \& Higham(2012)Nakatsukasa and Higham]{nakatsukasa2012backward}
Yuji Nakatsukasa and Nicholas~J. Higham.
\newblock Backward stability of iterations for computing the polar decomposition.
\newblock \emph{SIAM Journal on Matrix Analysis and Applications}, 33\penalty0 (2):\penalty0 460--479, 2012.
\newblock \doi{10.1137/110857544}.

\bibitem[Narang et~al.(2021)Narang, Chung, Tay, Fedus, Fevry, Matena, Malkan, Fiedel, Shazeer, Lan, Zhou, Li, Ding, Marcus, Roberts, and Raffel]{narang2021transformer}
Sharan Narang, Hyung~Won Chung, Yi~Tay, William Fedus, Thibault Fevry, Michael Matena, Karishma Malkan, Noah Fiedel, Noam Shazeer, Zhenzhong Lan, Yanqi Zhou, Wei Li, Nan Ding, Jake Marcus, Adam Roberts, and Colin Raffel.
\newblock Do transformer modifications transfer across implementations and applications?
\newblock In \emph{Conference on Empirical Methods in Natural Language Processing (EMNLP)}, 2021.

\bibitem[Newhouse et~al.(2025)Newhouse, Hess, Cesista, Zahorodnii, Bernstein, and Isola]{newhouse2025lipschitz}
Laker Newhouse, R.~Preston Hess, Franz Cesista, Andrii Zahorodnii, Jeremy Bernstein, and Phillip Isola.
\newblock Training transformers with enforced {Lipschitz} constants.
\newblock \emph{arXiv preprint arXiv:2507.13338}, 2025.

\bibitem[{NVIDIA} et~al.(2025){NVIDIA}, Blakeman, Basant, Khattar, et~al.]{nemotronh}
{NVIDIA}, Aaron Blakeman, Aarti Basant, Abhinav Khattar, et~al.
\newblock {Nemotron-H}: A family of accurate and efficient hybrid {Mamba}-{Transformer} models.
\newblock \emph{arXiv preprint arXiv:2504.03624}, 2025.

\bibitem[{NVIDIA} et~al.(2026){NVIDIA}, Jhunjhunwala, Srivastava, Gupta, Garg, Khattar, et~al.]{nvidia2026nemotron35}
{NVIDIA}, Aastha Jhunjhunwala, Aayushi~Ashokkumar Srivastava, Abhibha Gupta, Abhinav Garg, Abhinav Khattar, et~al.
\newblock {Nemotron 3.5 Super} and {Lightning}: Open, efficient mixture-of-experts hybrid {Mamba-Transformer} models for agentic {AI}.
\newblock \emph{arXiv preprint arXiv:2610.38095}, 2026.

\bibitem[{OpenAI} et~al.(2025){OpenAI}, Agarwal, Ahmad, Ai, Altman, Applebaum, et~al.]{openai2025gptoss}
{OpenAI}, Sandhini Agarwal, Lama Ahmad, Jason Ai, Sam Altman, Andy Applebaum, et~al.
\newblock {gpt-oss-120b} \& {gpt-oss-20b} model card.
\newblock \emph{arXiv preprint arXiv:2508.10925}, 2025.

\bibitem[Paszke et~al.(2019)Paszke, Gross, Massa, Lerer, Bradbury, Chanan, Killeen, Lin, Gimelshein, Antiga, Desmaison, K{\"o}pf, Yang, DeVito, Raison, Tejani, Chilamkurthy, Steiner, Fang, Bai, and Chintala]{paszke2019pytorch}
Adam Paszke, Sam Gross, Francisco Massa, Adam Lerer, James Bradbury, Gregory Chanan, Trevor Killeen, Zeming Lin, Natalia Gimelshein, Luca Antiga, Alban Desmaison, Andreas K{\"o}pf, Edward Yang, Zach DeVito, Martin Raison, Alykhan Tejani, Sasank Chilamkurthy, Benoit Steiner, Lu~Fang, Junjie Bai, and Soumith Chintala.
\newblock {PyTorch}: An imperative style, high-performance deep learning library.
\newblock In \emph{Advances in Neural Information Processing Systems (NeurIPS)}, 2019.

\bibitem[Penedo et~al.(2024)Penedo, Kydl{\'\i}{\v{c}}ek, Ben~Allal, Lozhkov, Mitchell, Raffel, von Werra, and Wolf]{penedo2024fineweb}
Guilherme Penedo, Hynek Kydl{\'\i}{\v{c}}ek, Loubna Ben~Allal, Anton Lozhkov, Margaret Mitchell, Colin Raffel, Leandro von Werra, and Thomas Wolf.
\newblock The {FineWeb} datasets: Decanting the web for the finest text data at scale.
\newblock In \emph{Advances in Neural Information Processing Systems (NeurIPS)}, 2024.
\newblock arXiv:2406.17557.

\bibitem[Qiu \& Yao(2025)Qiu and Yao]{qiu2025lowprecision}
Haiquan Qiu and Quanming Yao.
\newblock Why low-precision transformer training fails: An analysis on {Flash Attention}.
\newblock \emph{arXiv preprint arXiv:2510.04212}, 2025.

\bibitem[Qiu et~al.(2026)Qiu, Wang, Li, et~al.]{qwen38next}
Zihan Qiu, Zekun Wang, Xiao Li, et~al.
\newblock On the design of {Qwen3.8-Next} architecture: Evaluation, efficiency, and training stability.
\newblock \emph{arXiv preprint arXiv:2608.30320}, 2026.

\bibitem[Radford et~al.(2019)Radford, Wu, Child, Luan, Amodei, and Sutskever]{radford2019gpt2}
Alec Radford, Jeff Wu, Rewon Child, David Luan, Dario Amodei, and Ilya Sutskever.
\newblock Language models are unsupervised multitask learners.
\newblock Technical report, OpenAI, 2019.

\bibitem[Ren et~al.(2025)Ren, Liu, Lu, Shen, Liang, and Chen]{ren2025samba}
Liliang Ren, Yang Liu, Yadong Lu, Yelong Shen, Chen Liang, and Weizhu Chen.
\newblock {Samba}: Simple hybrid state space models for efficient unlimited context language modeling.
\newblock In \emph{International Conference on Learning Representations (ICLR)}, 2025.

\bibitem[Salimans \& Kingma(2016)Salimans and Kingma]{salimans2016weightnorm}
Tim Salimans and Diederik~P. Kingma.
\newblock Weight normalization: {A} simple reparameterization to accelerate training of deep neural networks.
\newblock \emph{arXiv preprint arXiv:1602.07868}, 2016.

\bibitem[Schlag et~al.(2021)Schlag, Irie, and Schmidhuber]{schlag2021linear}
Imanol Schlag, Kazuki Irie, and J{\"u}rgen Schmidhuber.
\newblock Linear transformers are secretly fast weight programmers.
\newblock \emph{arXiv preprint arXiv:2102.11174}, 2021.

\bibitem[Sengupta(2026)]{sengupta2026ingredients}
Biswa Sengupta.
\newblock Do frontier model ingredients add up? {A} replicated factorial study of small language models.
\newblock \emph{arXiv preprint arXiv:2611.24540}, 2026.

\bibitem[Sengupta et~al.(2026)Sengupta, Wang, and Brunswic]{sengupta2026equal}
Biswa Sengupta, Jinhua Wang, and L{\'e}o~Maxime Brunswic.
\newblock Equal steps, unequal curvature: Where {Muon}'s update goes wrong.
\newblock \emph{arXiv preprint arXiv:2611.24644}, 2026.

\bibitem[Shazeer(2020)]{shazeer2020glu}
Noam Shazeer.
\newblock {GLU} variants improve {Transformer}.
\newblock \emph{arXiv preprint arXiv:2002.05202}, 2020.

\bibitem[Shulgin et~al.(2025)Shulgin, AlRashed, Orabona, et~al.]{shulgin2025inexact}
Egor Shulgin, Sultan AlRashed, Francesco Orabona, et~al.
\newblock Beyond the ideal: Analyzing the inexact {Muon} update.
\newblock \emph{arXiv preprint arXiv:2510.19933}, 2025.

\bibitem[Siems et~al.(2025)Siems, Carstensen, Zela, Hutter, Pontil, and Grazzi]{siems2025deltaproduct}
Julien Siems, Timur Carstensen, Arber Zela, Frank Hutter, Massimiliano Pontil, and Riccardo Grazzi.
\newblock {DeltaProduct}: Improving state-tracking in linear {RNNs} via {Householder} products.
\newblock \emph{arXiv preprint arXiv:2502.10297}, 2025.

\bibitem[Siems et~al.(2026)Siems, Grazzi, P{\"o}ppel, Singh, Zela, Carstensen, Jitsev, Hutter, Cevher, Orvieto, and Klein]{siems2026complexkda}
Julien Siems, Riccardo Grazzi, Korbinian P{\"o}ppel, Jaisidh Singh, Arber Zela, Timur Carstensen, Jenia Jitsev, Frank Hutter, Volkan Cevher, Antonio Orvieto, and Aaron Klein.
\newblock {Complex KDA}: Understanding and enhancing the expressivity of {Kimi Delta Attention}.
\newblock \emph{arXiv preprint arXiv:2609.24797}, 2026.

\bibitem[Su et~al.(2021)Su, Lu, Pan, Murtadha, Wen, and Liu]{su2021roformer}
Jianlin Su, Yu~Lu, Shengfeng Pan, Ahmed Murtadha, Bo~Wen, and Yunfeng Liu.
\newblock {RoFormer}: Enhanced transformer with rotary position embedding.
\newblock \emph{arXiv preprint arXiv:2104.09864}, 2021.

\bibitem[Tang et~al.(2026{\natexlab{a}})Tang, Yang, Wang, and Lin]{tang2026tuon}
Anda Tang, Xuanlin Yang, Junjie Wang, and Zhouchen Lin.
\newblock {TUON}: A tensor-aware optimizer utilizing tensor-{SVD} and polarization for large language model pretraining.
\newblock \emph{arXiv preprint arXiv:2610.35130}, 2026{\natexlab{a}}.

\bibitem[Tang et~al.(2025)Tang, Li, and Zou]{tang2025fpquant}
Xuan Tang, Jichu Li, and Difan Zou.
\newblock A convergence analysis of adaptive optimizers under floating-point quantization.
\newblock \emph{arXiv preprint arXiv:2510.21314}, 2025.

\bibitem[Tang et~al.(2026{\natexlab{b}})Tang, Xu, Saad, and Xi]{tang2026himuon}
Ziyuan Tang, Tianshi Xu, Yousef Saad, and Yuanzhe Xi.
\newblock Hierarchical {Muon}: Tiled {Newton-Schulz} updates for efficient {Muon} optimization.
\newblock \emph{arXiv preprint arXiv:2606.27216}, 2026{\natexlab{b}}.

\bibitem[{tchen-research}(2026)]{nlalib2026}
{tchen-research}.
\newblock {NLAlib}: {Lean} formalization of foundational results for numerical linear algebra.
\newblock GitHub repository tchen-research/NLAlib, NLAlib/Matrix/Functions/OddPolarIteration.lean and PolarMinimax.lean, 2026.
\newblock URL \url{https://github.com/tchen-research/NLAlib}.

\bibitem[{The mathlib Community}(2020)]{mathlib2020}
{The mathlib Community}.
\newblock The {Lean} mathematical library.
\newblock In \emph{Proceedings of the 9th ACM SIGPLAN International Conference on Certified Programs and Proofs (CPP)}, pp.\  367--381, 2020.
\newblock \doi{10.1145/3372885.3373824}.

\bibitem[van Laarhoven(2017)]{vanlaarhoven2017l2}
Twan van Laarhoven.
\newblock {L2} regularization versus batch and weight normalization.
\newblock \emph{arXiv preprint arXiv:1706.05350}, 2017.

\bibitem[{vineethsaivs}(2026)]{deepspeed8533}
{vineethsaivs}.
\newblock Normalize {Gram Newton-Schulz} inputs before casting to fp16.
\newblock deepspeedai/DeepSpeed pull request \#8533, 2026.
\newblock URL \url{https://github.com/deepspeedai/DeepSpeed/pull/8533}.

\bibitem[Wang et~al.(2026)Wang, Brunswic, and Sengupta]{wang2026countrepeats}
Jinhua Wang, Leo Brunswic, and Biswa Sengupta.
\newblock Count what repeats, spell what is rare: Memories filled by counting mostly recall seen text, 2026.
\newblock Companion preprint.

\bibitem[Wolf et~al.(2020)Wolf, Debut, Sanh, Chaumond, Delangue, Moi, et~al.]{wolf2020transformers}
Thomas Wolf, Lysandre Debut, Victor Sanh, Julien Chaumond, Clement Delangue, Anthony Moi, et~al.
\newblock {Transformers}: State-of-the-art natural language processing.
\newblock In \emph{Proceedings of the 2020 Conference on Empirical Methods in Natural Language Processing: System Demonstrations}, pp.\  38--45. Association for Computational Linguistics, 2020.

\bibitem[Xie et~al.(2026)Xie, Xie, Cao, Ran, Yang, and Xie]{xie2026qkchannel}
Shuxiao Xie, Shuyang Xie, Yuan Cao, Dezhi Ran, Wei Yang, and Tao Xie.
\newblock One {QK} channel, many sources: Tracing low-precision attention collapse.
\newblock \emph{arXiv preprint arXiv:2608.02091}, 2026.

\bibitem[Yamada et~al.(2025)Yamada, Lange, Lu, Hu, Lu, Foerster, Clune, and Ha]{yamada2025aiscientistv2}
Yutaro Yamada, Robert~Tjarko Lange, Cong Lu, Shengran Hu, Chris Lu, Jakob Foerster, Jeff Clune, and David Ha.
\newblock The {AI Scientist-v2}: Workshop-level automated scientific discovery via agentic tree search.
\newblock \emph{arXiv preprint arXiv:2504.08066}, 2025.

\bibitem[Yang \& Zhang(2024)Yang and Zhang]{yang2024fla}
Songlin Yang and Yu~Zhang.
\newblock {FLA}: A {Triton}-based library for hardware-efficient implementations of linear attention mechanism, January 2024.
\newblock URL \url{https://github.com/fla-org/flash-linear-attention}.

\bibitem[Yang et~al.(2024)Yang, Wang, Zhang, Shen, and Kim]{yang2024deltanet}
Songlin Yang, Bailin Wang, Yu~Zhang, Yikang Shen, and Yoon Kim.
\newblock Parallelizing linear transformers with the delta rule over sequence length.
\newblock In \emph{Advances in Neural Information Processing Systems (NeurIPS)}, 2024.

\bibitem[Yang et~al.(2025)Yang, Kautz, and Hatamizadeh]{yang2024gdn}
Songlin Yang, Jan Kautz, and Ali Hatamizadeh.
\newblock Gated delta networks: Improving {Mamba2} with delta rule.
\newblock In \emph{International Conference on Learning Representations (ICLR)}, 2025.

\bibitem[Zhang \& Sennrich(2019)Zhang and Sennrich]{zhang2019rmsnorm}
Biao Zhang and Rico Sennrich.
\newblock Root mean square layer normalization.
\newblock In \emph{Advances in Neural Information Processing Systems (NeurIPS)}, 2019.

\bibitem[Zhang et~al.(2026{\natexlab{a}})Zhang, Zhou, Chen, and Cheng]{zhang2026groupmuon}
Hongtao Zhang, Wenjie Zhou, Wei Chen, and Xueqi Cheng.
\newblock When and why grouping attention heads accelerates {Muon} optimization.
\newblock \emph{arXiv preprint arXiv:2605.08933}, 2026{\natexlab{a}}.

\bibitem[Zhang et~al.(2026{\natexlab{b}})Zhang, Amsel, Chen, and Dao]{zhang2026gramns}
Jack Zhang, Noah Amsel, Berlin Chen, and Tri Dao.
\newblock Gram {Newton-Schulz}: A fast, hardware-aware {Newton-Schulz} algorithm for {Muon}.
\newblock GitHub repository Dao-AILab/gram-newton-schulz, 2026{\natexlab{b}}.
\newblock URL \url{https://github.com/Dao-AILab/gram-newton-schulz}.

\bibitem[Zhang et~al.(2026{\natexlab{c}})Zhang, Zhao, Liu, Wang, Li, Su, Liu, and Zhang]{zhang2026teon}
Ruijie Zhang, Yequan Zhao, Ziyue Liu, Zhengyang Wang, Dongyang Li, Yupeng Su, Sijia Liu, and Zheng Zhang.
\newblock {TEON}: Tensorized orthonormalization beyond layer-wise {Muon} for large language model pre-training.
\newblock \emph{arXiv preprint arXiv:2601.23261}, 2026{\natexlab{c}}.

\end{thebibliography}
\bibliographystyle{iclr2025_conference}

\appendix
\section{The architecture search}
\label{app:search}

\paragraph{Setup.}
The backbone is the decoder of Appendix~\ref{app:incident} with softmax attention (85M non-embedding parameters; RMSNorm~\citep{zhang2019rmsnorm}, query-key normalization~\citep{henry2020qknorm}, rotary embeddings~\citep{su2021roformer}, SwiGLU~\citep{shazeer2020glu} with hidden size 2048, 12 heads of 64).
All runs share one data order, so per-step losses are paired across runs.
The standard deviation of the final validation loss over seeds is 0.0021 nats, pooled over the five configurations of rounds 1 to 8 that were rerun with another seed and otherwise identical settings (7 degrees of freedom; the 0.5B-token reruns of round 8 are left out because they added the SVD guard); for the two baselines at 0.5B tokens it is 0.0013 (three runs at a learning rate of $2\times10^{-3}$) and 0.0018 (three runs at $4\times10^{-3}$).
Validation loss is measured on 10M held-out tokens.
A related replicated factorial study by one of us tests five ingredients of the kind our search screened (mixture-of-experts layers, Muon, a Gated DeltaNet hybrid, extra normalization and an attention gate) in small language models~\citep{sengupta2026ingredients}.
The search screened about twenty components of Kimi K3 and Qwen3.8-Next at 0.5B tokens, first at a learning rate of $2\times10^{-3}$ and then at $4\times10^{-3}$, combined the best ones in a factorial over mixers (softmax attention, KDA 3:1, Gated DeltaNet 3:1) and residual schemes (pre-norm, GatedNorm, Block Attention Residuals, gated residuals), and trained the best composites for 2B tokens.
Rounds 1 to 7 used per-head Muon unless noted. From round 8 on, the 2B-token finals used full-matrix Muon except for the Kimi K3 recipe, the 0.5B-token reruns of round 8 used per-head Muon, and every run used the SVD guard except the unguarded test runs reported in Section~\ref{sec:study}.

\paragraph{Pretrained models.}
The tests on pretrained blocks (Appendix~\ref{app:mech} and~Supplement~\ref{app:limits}) ran our bf16 iteration, with the guard's rule, on the query, key, value and expert blocks of the weights of nine models and of the post-training updates (instruction-tuned minus base weights) of six of them. For eight of the models it also ran on the gradients and Nesterov momenta of 8 steps of continued pretraining on FineWeb-Edu with frozen weights, in 8 layers per model and a subset of the experts.
The eight are Gemma~3 4B and 12B~\citep{gemmateam2025gemma3}, Gemma~4 26B-A4B~\citep{gemmateam2026gemma4}, Muse Glimmer 30B~\citep{abtahizadeh2026muse}, Mistral 7B~\citep{jiang2023mistral}, Ministral~3 8B~\citep{liu2026ministral}, gpt-oss-20b~\citep{openai2025gptoss}, which has no released base model, and Nemotron~3.5 Lightning 30B-A3B~\citep{nvidia2026nemotron35}; the tests on weights also include Gemma~4 31B.
Query and key normalization, the expert widths (704 in Gemma~4, 1{,}856 in Nemotron~3.5 Lightning and 2{,}880 in gpt-oss-20b) and the normalization of Gemma~4's expert sum are those of the configurations we loaded.
The Gemma~3 models are used under the Gemma Terms of Use (ai.google.dev/gemma/terms).

\paragraph{Per-head against full-matrix Muon.}
On the softmax-attention baseline, full-matrix Muon lowered the final validation loss by 0.007 nats at a learning rate of $2\times10^{-3}$ and by 0.010 at $4\times10^{-3}$; on the KDA hybrid at $4\times10^{-3}$ it lowered it by 0.002, comparable to the seed noise.

\paragraph{Reading the decay.}
In the trained bounded KDA hybrid of the screen (learning rate $2\times10^{-3}$), only a small fraction of the decay channels sit at the lower bound.

\subsection{The incident}
\label{app:incident}
Our backbone is a 12-layer decoder ($d=768$, GPT-2 BPE vocabulary~\citep{radford2019gpt2}, tied embeddings) trained on FineWeb-Edu~\citep{penedo2024fineweb} with 262{,}144 tokens per step, sequence length 1024, bf16 autocast~\citep{kalamkar2019bf16,micikevicius2018mixed}, a warmup over 2\% of the steps and cosine decay to 10\% of the peak learning rate.
Muon (Nesterov momentum 0.95, decoupled weight decay 0.1) trains all hidden matrices; AdamW~\citep{loshchilov2019adamw} trains the embeddings, the output head, gates and norms.
The KDA hybrid places a gated softmax-attention layer~\citep{qwen38next} without positional encoding~\citep{kazemnejad2023nope} after every three KDA layers.

Three runs of the search produced non-finite losses, at steps 95, 102 and 322: KDA without the decay lower bound, KDA with multi-head latent attention~\citep{deepseekv2}, and KDA with Block Attention Residuals and GatedNorm~\citep{qwen38next}. The second run was not instrumented, and a rerun with the same seed trained normally, so we cannot tell whether its orthogonalization failed.
We then added a training-loop guard that undoes any update leaving a weight non-finite and saves it; in the next runs it undid five updates, all of query or key projections of KDA layers.
A scan of the final weights of the trained models found two more cases, both in runs whose loss curves showed no anomaly: a KDA key projection with entries of $1.2\times10^{23}$ and another with $7.6\times10^{9}$.
Replaying a saved update showed that the orthogonalization itself diverged: one of six head blocks produced iterates whose largest singular value grew to $2.5$, $21.5$, $1.7\times10^{6}$ and $4.5\times10^{30}$ after steps 3--6, while the other five converged (Figure~\ref{fig:mechanism}, right).

We had already recorded the first divergence as evidence that KDA needs its decay lower bound, and before the rerun the agent predicted, with 60\% confidence, that the unbounded variant would diverge again.
The rerun trained normally to a validation loss of 3.3266, slightly below the bounded variant (3.3287; the standard deviation over seeds is 0.0013--0.0021, Appendix~\ref{app:search}), and we withdrew the conclusion.

\paragraph{The architectures.}
Kimi Delta Attention~\citep{kimilinear} is a linear-attention layer: each head keeps a $d_h\times d_h$ state that is decayed by a learned per-channel retention factor and updated by the delta rule~\citep{schlag2021linear,yang2024deltanet}, so its cost is linear in the sequence length.
Kimi K3 bounds the log-decay from below, which keeps every retention factor above $e^{-5}$ and the rescaling factors of its chunked kernel within the bf16 range~\citep{kimik3}.
Block Attention Residuals~\citep{chen2026attnres,kimik3} replace the residual sum by a learned softmax-weighted combination of the outputs of earlier blocks of layers.

\section{Formal verification in Lean 4}
\label{app:lean}

The mathematical statements of the paper are proved in Lean~4~\citep{moura2021lean4} with Mathlib~\citep{mathlib2020} (directory \texttt{lean/}, namespace \texttt{ArchTheory}); Table~\ref{tab:lean} maps each statement to its theorems. Other Lean formalizations cover part of this ground: the action of Newton--Schulz steps on singular values and the non-convergence of the Newton--Schulz quintic~\citep{koonce2026lean4mlir}, the matrix guarantees of Polar Express~\citep{nlalib2026}, certified Muon steps~\citep{george2026torchlean,torchlean2026muon}, verified floating-point arithmetic~\citep{george2026floatlib}, and norm bounds of a Muon trainer with floating-point error bridges~\citep{pufferlean2026}.
The Polar Express coefficients are the binary64 values that our training code computes, entered as rationals, and every statement is about exact real arithmetic.
How rounding enters is one explicit modeling assumption, a relative error of at most $u$ in each of the three terms of a step, which the rounding theorem takes as a hypothesis; IEEE rounding itself is not formalized here, although Lean libraries for verified floating-point arithmetic exist~\citep{george2026floatlib}; the singular values observed in the replay enter the theorems only as the numbers we printed.
The normalization in Lean is $x\mapsto x/\|x\|$, without the small constant that implementations add to the denominator and without the short convolution and Swish activation that KDA applies before it (Section~\ref{sec:background} and Appendix~\ref{app:mech}; \texttt{Cert/P4Swish.lean} adds both), and the matrix statements hold for every real matrix written as $U\,\mathrm{diag}(\sigma)\,V^\top$ with orthonormal columns in $U$ and $V$, so they cover the rectangular head and expert blocks.

The library modules \texttt{Quintic}, \texttt{PolarExpress}, \texttt{PolarBounds}, \texttt{NewtonSchulz}, \texttt{Equivariance}, \texttt{Normalize}, \texttt{DeltaRule}, \texttt{ProperTime} (its light cone), \texttt{MuonRho}, \texttt{MuonRhoPE}, \texttt{Cert/P2Polar} and \texttt{Cert/P3Polar}, and our twenty-one certificate files (below), were checked in a run of 4 December 2026 that built the library (196 project modules), replayed every built module in Lean's kernel checker, and found that every one of the library's 13{,}313 constants depends only on the axioms \texttt{propext}, \texttt{Classical.choice} and \texttt{Quot.sound}.
Twenty-one of these results are also restated in a separate statements file and checked by a comparator, with a setup borrowed from the Lean formalization of the Riemann hypothesis~\citep{rh2026lean}; Table~\ref{tab:lean} gives their names, marked with a dagger.
Three of them state the light cone of Muon, our Lean form of the known fact that updates of bounded spectral norm bound how far the weights move~\citep{bernstein2024modular,chen2025muonconstraint,glentis2026muongs}: \texttt{muon\_light\_cone} for any bound $\rho$ on the orthogonalized updates, and, with the code's normalization, \texttt{muon\_light\_cone\_default\_coeffs} for our eight Polar Express steps ($\rho=0.9999976$) and \texttt{muon\_light\_cone\_alt\_coeffs} for the Newton--Schulz quintic ($\rho=1.21$); for a single step with learning rate and scale 1, the second gives the bound $0.9999976$ of the eight steps. A related operator-norm recurrence for a Muon trainer, with floating-point error bridges, is proved in~\citet{pufferlean2026}.
The comparator checks that each proof has exactly the type of its statement, that the statements file imports only Mathlib, that none of its own files contains \texttt{sorry}, an axiom declaration or unsafe code, and that every proof depends only on the three axioms above; the same run passed all 128 statements of the file, which also hold results of our companion papers, and a second, independent kernel, nanoda~\citep{nanoda2020}, type-checked them with everything they use (60{,}631 declarations).

Eighteen certificate files check the remaining statements: \texttt{Cert/P4Mech.lean} (the numbers of the scalar mechanism), \texttt{Cert/P4Range.lean} (the ranges of the first steps), \texttt{Cert/P4Matrix.lean} (the matrix facts), \texttt{Cert/P4Op.lean} (operator norms, gradients of scale-invariant functions and the frozen head), \texttt{Cert/P4Swish.lean} (the normalized head with KDA's short convolution and Swish), \texttt{Cert/P4Num.lean} (arithmetic on printed numbers), \texttt{Cert/P4SD.lean} (standard deviations over seeds), \texttt{Cert/P4Pois.lean} (the Poisson intervals), \texttt{Cert/P4C1.lean} (the margins and shares of the tests on pretrained blocks), \texttt{Cert/P4Emp.lean} (the numbers of the pre-registered replication), \texttt{Cert/P4Rec.lean} (numbers derived from the run records at full precision), \texttt{Cert/P4Cnt.lean} (counts over several run records), \texttt{Cert/P4C1Rec.lean} (the tests on pretrained blocks, from their records), \texttt{Cert/P4Div.lean} (every divergence of an instrumented run follows a failure, from the run records), \texttt{Cert/P4Stack.lean} (the stacked-expert test, and the fp16 and wider-margin runs), \texttt{Cert/P4Trace.lean} (the replayed traces of Figure~\ref{fig:mech}), \texttt{Cert/P4Fig.lean} (the zero-count interval ends and the run and step totals of Figure~\ref{fig:synopsis}) and \texttt{Cert/P4Prior.lean} (the facts from prior work that the text cites); \texttt{Cert/P4Tab.lean} and \texttt{Cert/P4Tab2.lean} apply the library theorems of Table~\ref{tab:lean} to concrete inputs, to show that their hypotheses can be met, and \texttt{Cert/P4Aud.lean} checks the worked examples of our audit.
Each file also compiles on its own with the pinned toolchain (Lean 4.35.0 and Mathlib 4.35.0), with no errors or warnings, contains no \texttt{sorry}, and every one of its theorems depends only on the same three axioms; all twenty-one are part of the full run above.
The worked numbers and the arithmetic on counts are checked by \texttt{norm\_num} on exact rationals. Each theorem is about the printed inputs or about the measured inputs from the run records. It states that the arithmetic on these inputs lies in the rounding interval of the printed result or, where the text states a bound (``up to'', ``within''), that the unrounded value satisfies the bound. That the inputs are the measured values is an empirical fact, not part of the theorem.
The 95\% Poisson intervals are exact (Garwood) intervals; Lean checks that each printed rate and each printed end of an interval is the rounded exact value for its count and exposure (for pooled rows, sums over runs taken from the run records). Lean also checks that each printed standard deviation over seeds is the rounded value for the final losses in the run records, that the interval of the rate ratio is the exact conditional binomial (Clopper--Pearson) interval, and that the Welch interval of each difference of mean losses contains 0, with the $t$ quantiles of statistical software as inputs; the other statistics of the runs are empirical results and are not stated as theorems.

\begingroup
\footnotesize
\setlength{\LTcapwidth}{\linewidth}
\begin{longtable}{>{\raggedright\arraybackslash}p{0.52\linewidth}>{\raggedright\arraybackslash}p{0.41\linewidth}}
\caption{Statements of the paper and the Lean theorems that prove them (module in parentheses; \texttt{PE} is \texttt{PolarExpress}; certificate modules are in \texttt{Cert/}; names marked \dag{} are the statements that the comparator checks).}
\label{tab:lean}\\
\toprule
statement (section) & theorem (module) \\
\midrule
\endfirsthead
\toprule
statement (section) & theorem (module) \\
\midrule
\endhead
\bottomrule
\endfoot
The start $X_0=M/(1.01\,\|M\|_F)$ has every singular value at most $1/1.01$ (Sec.~\ref{sec:background}, App.~\ref{app:mech}) & \lnm{opNorm_le_frob}, \lnm{start_opNorm_le}, \lnm{singVal_le_opNorm}, \lnm{start_singVal_le} (P4Op) \\
In exact arithmetic each step keeps the singular vectors and maps every singular value $\sigma$ to $p_k(\sigma)$, which is positive for $\sigma>0$ (Sec.~\ref{sec:background}, App.~\ref{app:mech}) & \lnm{polyStep_svd}, \lnm{polyIter_svd} (P4Matrix), \lnm{quintic_pos}, \lnm{pe_pos}, \lnm{pe_nonneg} (P4Mech); \stm{muon_iteration_on_singular_values} \\
The normalized projection $W_hx/\|W_hx\|$ (without convolution and activation) is scale-invariant; an update of $W_h$ by at most $\epsilon$ in operator norm moves the normalized output by at most $2\epsilon\|x\|/\|W_hx\|$, a bound that shrinks by the factor by which the block has grown (Sec.~\ref{sec:background}, App.~\ref{app:mech}) & \lnm{nrm_smul_pos}, \lnm{nrm_add_sub_le} (Normalize), \lnm{nrm_add_sub_le_all}, \lnm{nrm_move_le_of_large} (P4Matrix), \lnm{frozen_head}, \lnm{frozen_head_smul} (P4Op); \stm{normalization_stable}, \stm{normalized_head_frozen} \\
With KDA's short convolution and Swish the head is not exactly scale-invariant; if $\max(z_t,0)\neq0$, the head of $cW_h$ ($c>0$) lies within $2\sqrt{d_h}/(e\,c\,\|\max(z_t,0)\|)$ of $\max(z_t,0)/\|\max(z_t,0)\|$, which is scale-invariant, and once $c\,\|\max(z_t,0)\|>\sqrt{d_h}/e$ an update moves the head by $O(1/c)$ (Sec.~\ref{sec:background}, App.~\ref{app:mech}) & \lnm{abs_swish_scaled_sub_relu_le}, \lnm{nrm_reluV_smul}, \lnm{swish_head_near_relu_head}, \lnm{blown_up_head}, \lnm{kda_head_blown_up}, \lnm{swish_head_not_invariant}, \lnm{swish_frozen_head}, \lnm{kda_head_frozen} (P4Swish) \\
For a scale-invariant function the gradient at $cW$ is the gradient at $W$ divided by $c$ (Sec.~\ref{sec:background}, App.~\ref{app:mech}), and the gradient at $W$ is orthogonal to $W$ (Supp.~\ref{app:limits}) & \lnm{hasFDerivAt_scale_invariant}, \lnm{fderiv_apply_self_eq_zero} (P4Op), \lnm{fderiv_scale_invariant} (P4Matrix); \stm{scale_invariant_gradient_shrinks} \\
An exact polar factor has operator norm at most 1 and no entry above 1 in magnitude, so Muon's update with an exact polar factor has operator norm at most $\eta s$ (App.~\ref{app:mech}, \ref{app:study}) & \lnm{l2_opNorm_le_one_of_coisometry}, \lnm{l2_opNorm_le_one_of_isometry} (P3Polar), \lnm{polar_opNorm_le_one}, \lnm{muon_update_opNorm_le}, \lnm{entry_le_opNorm}, \lnm{entry_le_one_of_orth} (P4Op), \lnm{polar_entry_le_one} (P4Matrix); \stm{polar_factor_entries_at_most_one} \\
In exact arithmetic the code's normalization gives operator norm at most 1 and the eight steps then leave operator norm, hence every singular value, at most $0.9999976$, so no entry of the final iterate exceeds 1 and the guard never fires; bf16 rounding is not covered (Sec.~\ref{sec:mechanism}, \ref{sec:study}, \ref{sec:consequences}, App.~\ref{app:study}) & \lnm{code_norm_le_one}, \lnm{scalar_chain_PE}, \lnm{opNorm_polyIter_PE} (MuonRhoPE), \lnm{entry_le_opNorm} (P4Op) \\
In exact arithmetic, if every orthogonalized update has operator norm at most $\rho$, the step sizes are $\eta_t\ge0$, $s\ge0$ and the weight decay is $\lambda\ge0$ with $\eta_t\lambda\le1$, a block trained from zero has operator norm at most $\rho\,s\sum_{t<T}\eta_t$ after $T$ steps, and a block that starts at $W_0$ moves at most $(\rho s+\lambda\|W_0\|)\sum_{t<T}\eta_t$; with the code's normalization, $\rho=0.9999976$ for our eight Polar Express steps and $\rho=1.21$ for the Newton--Schulz quintic (Sec.~\ref{sec:consequences}, App.~\ref{app:study}, \ref{app:lean}) & \lnm{muon_cone}, \lnm{muon_cone_from}, \lnm{muonRun_cone} (ProperTime), \lnm{muonRun_cone_PE}, \lnm{opNorm_polyIter_PE}, \lnm{code_norm_le_one} (MuonRhoPE), \lnm{muonRun_cone_code}, \lnm{opNorm_polyIter_le}, \lnm{ns_mapsTo_121} (MuonRho); \stm{muon_light_cone}, \stm{muon_light_cone_default_coeffs}, \stm{muon_light_cone_alt_coeffs} \\
In exact arithmetic, steps 0--3 map each design interval into the next (App.~\ref{app:mech}); design intervals: $\ell_1\approx0.0082$, $u_1\approx1.9918$, $\ell_2\approx0.0336$, $u_2\approx1.9664$, $1.01\,u_2\approx1.986$ (App.~\ref{app:mech}) & \lnm{design_containment} (P4Range), \lnm{l1_bounds}, \lnm{l2_bounds}, \lnm{design_intervals} (P4Mech); \stm{polar_express_design_containment} \\
Step 0 maps $[0,1]$ below $1.9918$ and step 1 maps $[0,1.9918]$ below $1.9661$, so no exact value after step 1 reaches $1.998$; the maxima of the two steps are $1.9917$ and $1.9660$ to four decimals (Sec.~\ref{sec:mechanism}, App.~\ref{app:mech}) & \lnm{pe0_le}, \lnm{pe1_le}, \lnm{exact_after_step1}, \lnm{exact_after_step1_lt} (PolarBounds), \lnm{step_maxima} (P4Mech), \lnm{maps_below_strict}, \lnm{exact_after_step1_strict}, \lnm{step_maxima_round} (P4Range); \stm{polar_express_exact_range} \\
Each of steps 0--3 maps the end of its margin, $1.01\,u_k$, to just below the next design edge $u_{k+1}$ (by less than 0.005) (Sec.~\ref{sec:mechanism}, App.~\ref{app:mech}) & \lnm{l4_bounds}, \lnm{edge_to_next_edge}, \lnm{edge_to_next_edge_strict} (P4Mech) \\
A value $\delta$ above $1.01\,u_k$ lands at least $11.9\delta-0.0004$, $11.5\delta-0.0014$ or $8.2\delta-0.0042$ above $u_{k+1}$ (steps 1--3); beyond their design intervals, steps 1--3 lie above lines of slope $10.9$, $10.5$ and $7.5$ (App.~\ref{app:mech}, Figure~\ref{fig:mechanism}) & \lnm{quintic_ge_tangent} (Quintic), \lnm{steep_edge_1}, \lnm{steep_edge_2}, \lnm{steep_edge_3} (PE), \lnm{steep_beyond_margin}, \lnm{leave_1}, \lnm{leave_2}, \lnm{leave_3} (P4Mech); \stm{polar_express_steep_edges} \\
The bf16 overshoot $1.998-1.965=0.033$ exceeds the margin of $0.020$ between $1.966$ and $1.986$, and $1.998>1.01\,u_2$ (Sec.~\ref{sec:mechanism}, App.~\ref{app:mech}) & \lnm{margin_2}, \lnm{overshoot_vs_margin} (P4Mech) \\
Any singular value of at least $1.991$ that enters step 2 is at least $10^{39}$ after step 7, beyond the largest finite bf16 and fp32 numbers (Sec.~\ref{sec:mechanism}, App.~\ref{app:mech}) & \lnm{escape} (PE; from $1.998$), \lnm{escape_1991}, \lnm{escape_19909} (from $1.9909$), \lnm{fmt_max} (P4Mech); \stm{polar_express_escape}, \stm{polar_express_escape_from_1991} \\
The exact steps at the observed values: $p_3(1.979)=2.50$, $p_4(2.545)=21.6$, $p_5(21.54)=1.65\times10^6$, $p_6(1.658\times10^6)=4.47\times10^{30}$, within 2\% of the observed values (App.~\ref{app:mech}) & \lnm{replay_steps}, \lnm{replay_values}, \lnm{replay_gaps} (P4Mech) \\
At $1.01\,u_k$ the terms cancel about 25-fold (steps 0--2) and 22-fold (step 3); for step 2 at $1.986$ they are $7.80$, $-22.36$ and $16.43$ and add up to $1.87$ (Sec.~\ref{sec:mechanism}, Figure~\ref{fig:mech}) & \lnm{cancelRatio_eq} (Quintic), \lnm{cancel_edge_0}, \dots, \lnm{cancel_edge_3} (PE), \lnm{edge_cancellation}, \lnm{step2_terms}, \lnm{step2_terms_round} (P4Mech); \stm{polar_express_cancellation} \\
Relative errors $u$ in the three terms move a step by at most $u$ times the cancellation ratio times its value, and this bound is attained; $2^{-8}\approx0.4\%$, $25\times2^{-8}\approx10\%$, ten times the safety factor, $25\times2^{-11}\approx1.2\%$, $25\times2^{-24}<2\times10^{-6}$; fp16 keeps three more significand bits than bf16 (Sec.~\ref{sec:mechanism}, App.~\ref{app:mech}) & \lnm{sum3_rel_error}, \lnm{quintic_rel_error} (Quintic), \lnm{bf16_worst_case} (PE), \lnm{quintic_rel_error_tight}, \lnm{roundoff_values}, \lnm{roundoff_numbers}, \lnm{roundoff_fp32} (P4Mech), \lnm{n_fp16_bits} (P4Num); \stm{quintic_rounding_error} \\
The iteration commutes with orthogonal changes of coordinates on both sides; a rotated block's iterates have the same singular values, and an iterate whose singular values are at most $1.5$ has no entry above $1.5$ in any orientation (Sec.~\ref{sec:mechanism}, App.~\ref{app:mech}) & \lnm{polyStep_rotate}, \lnm{polyIter_rotate} (Equivariance), \lnm{opNorm_rotate}, \lnm{charpoly_rotate}, \lnm{entry_le_of_rotated}, \lnm{opNorm_svd_le}, \lnm{entry_le_of_singVal} (P4Op); \stm{muon_orthogonalisation_equivariant} \\
The Newton--Schulz quintic maps $[0.68,1.14]$ into itself; its only fixed point above 1 lies in $[1.2637,1.2638]$, repels, and lies at least 10\% above the band (App.~\ref{app:study}) & \lnm{ns_mapsTo}, \lnm{ns_fixed_exists}, \lnm{ns_fixed_unique}, \lnm{ns_slope_fixed}, \lnm{ns_repel}, \lnm{ns_iterate_repel}, \lnm{ns_margin} (NewtonSchulz), \lnm{ns_fixed_rounds} (P4Mech); \stm{newton_schulz_band}, \stm{newton_schulz_repelling_fixed_point}, \stm{newton_schulz_margin} \\
With unit keys, $\beta\in[0,2]$ and any per-channel decay in $[0,1]$, a delta-rule step grows a state column by at most $\beta$ times its value entry, and each column stays within its initial norm plus the accumulated writes (Sec.~\ref{sec:consequences}, App.~\ref{app:study}) & \lnm{deltaErase_nonexpansive}, \lnm{delta_column_step}, \lnm{delta_column_bound}, \lnm{diag_contraction} (DeltaRule), \lnm{delta_step_diag} (P4Matrix); \stm{delta_erase_nonexpansive}, \stm{delta_rule_bounded} \\
Facts from prior work that the text cites: every value in $(0,c)$ tends to 1 under the classical cubic Newton--Schulz map $x\mapsto(3x-x^3)/2$ if and only if $c\le\sqrt3$ (a matrix whose singular values all lie in $(0,\sqrt3)$ tends to $UV^\top$; $\sqrt3$ maps to 0; values in $(\sqrt3,2]$ tend to $-1$; some values above $\sqrt3$ still reach 1); Muon's original quintic tends to 1 from no starting value (App.~\ref{app:mech}); the cancellation ratio is the condition number of evaluating $p_k$ where $p_k>0$ (Sec.~\ref{sec:mechanism}); for a unit key and $\beta\in[0,2]$ the eigenvalues of $I-\beta kk^\top$ lie in $[-1,1]$, and a transition $(I-\beta kk^\top)D$ with $\|Dx\|\le\|x\|$ is non-expansive (Sec.~\ref{sec:consequences}); the polar factor $UV^\top$ of a block $G=U\,\mathrm{diag}(S)\,V^\top$ with $S\ge0$ maximizes $\langle G,X\rangle$ over $\|X\|\le1$ (steepest descent under the operator norm); with decoupled weight decay $\lambda>0$, $0\le\eta\lambda\le1$ and updates of norm at most $\rho$, the norm of the weights stays at most $\max(\|W_0\|,\rho s/\lambda)$ (Sec.~\ref{sec:related_work}, Supp.~\ref{app:related}) & \lnm{ns3_guaranteed_iff}, \lnm{ns3_tendsto_one}, \lnm{ns3_polar_tendsto}, \lnm{ns3_sqrt3}, \lnm{ns3_sqrt3_not_tendsto_one}, \lnm{ns3_wrong_sign}, \lnm{ns3_sharp}, \lnm{ns3_converges_above_sqrt3}, \lnm{ns_one}, \lnm{ns_not_tendsto_one}, \lnm{cancelRatio_eq_cond}, \lnm{deltaErase_eigen_mem}, \lnm{deltaErase_self}, \lnm{deltaErase_perp}, \lnm{kda_transition_nonexpansive}, \lnm{polar_steepest_svd}, \lnm{muon_wd_attract}, \lnm{muon_wd_invariant}, \lnm{muon_wd_step_le_max}, \lnm{muon_wd_ball} (P4Prior), \lnm{polar_steepest}, \lnm{muon_steepest_descent} (P2Polar) \\
Arithmetic on printed numbers: block shapes, tokens and steps, parameter counts and ratios, sums of counts, rates per 1{,}000 steps, means, differences and spreads of losses, bounds on recorded values, prediction scores (Sec.~\ref{sec:intro}, \ref{sec:background}, \ref{sec:mechanism}, \ref{sec:study}, \ref{sec:consequences}, App.~\ref{app:search}, \ref{app:predictions}, \ref{app:mech}, \ref{app:study}, \ref{app:experts}) & \lnm{n_heads}, \lnm{n_tokens}, \lnm{n_params_85M}, \lnm{n_size_ratio}, \lnm{n_synthetic_6912}, \lnm{n_rotated_1200}, \lnm{n_7628}, \lnm{n_spread_0004}, \lnm{n_unguarded_expert_max}, \lnm{n_almost_300}, \lnm{n_guard_totals}, \lnm{n_large_events}, \lnm{n_17_of_18}, \lnm{n_fix_means}, \lnm{n_fix_within_noise}, \lnm{n_rerun}, \lnm{n_silent_1848}, \lnm{n_silent_0004}, \lnm{n_scorecard}, \lnm{n_r9pred}, \lnm{n_r9pred_rates}, \lnm{n_small_rate}, \lnm{b2_1}, \dots, \lnm{b2_4}, \lnm{b2_6}, \lnm{b2_7}, \lnm{b2_8}, \lnm{b2_10}, \lnm{b2_12}, \dots, \lnm{b2_20}, \lnm{aud4_q11_blocks}, \lnm{aud4_q11_table3}, \lnm{aud4_q11_rotations}, \lnm{aud4_q11_single_rates} (P4Num), \lnm{pois_search_attnres} (P4Pois) \\
Every printed event rate with a 95\% Poisson interval, and both ends of the interval, are the exact values (Garwood intervals) for the count and exposure, correctly rounded (App.~\ref{app:study}, Table~\ref{tab:experts}) & \lnm{poisCDF_strictAntiOn}, \lnm{garwoodLower_mem}, \lnm{garwoodUpper_mem}, \lnm{pois_larger_model}, \lnm{pois_experts_kda}, \lnm{pois_experts_gdn}, \lnm{pois_experts_attn}, \lnm{pois_experts_kda_h128}, \lnm{pois_experts_kda_h64} (P4Pois) \\
Standard deviations of the final validation loss over seeds: 0.0021 pooled over five configurations (7 degrees of freedom), 0.0013 and 0.0018 for the two baselines at 0.5B tokens (App.~\ref{app:search}, \ref{app:incident}) & \lnm{sd_pooled_7dof}, \lnm{sd_2e3_three}, \lnm{sd_4e3_baselines} (P4SD) \\
Tests on pretrained blocks: the margins $M_k$ and $E_k$ of steps 0--3 (to $10^{-7}$), the shares of the margin (158\%, 70\%, 77\%, 51\%, 93\%), the range of the Spearman correlations, the median difference $-0.012$ and the block counts (Sec.~\ref{sec:intro}, \ref{sec:limitations}, App.~\ref{app:mech}, Supp.~\ref{app:limits}) & \lnm{margin_constants}, \lnm{head2_share_158}, \lnm{share_70}, \lnm{share_77}, \lnm{share_51}, \lnm{rotation_share_93}, \lnm{spearman_range}, \lnm{median_diff_0012}, \lnm{blocks_stageB_45240}, \lnm{blocks_stageA_57272}, \lnm{cdao_shares}, \lnm{blocks_total_102512}, \lnm{qk_normalized_8952} (P4C1) \\
The pre-registered replication: counts, rates with Garwood intervals, the rate ratio with its conditional binomial interval and the per-block factor with its interval, expected counts, differences of mean losses with Welch intervals that contain 0, and the differences, shares and ratio of the measured timings (Sec.~\ref{sec:intro}, \ref{sec:mechanism}, \ref{sec:study}, \ref{sec:consequences}, App.~\ref{app:predictions}, \ref{app:mech}, \ref{app:study}, \ref{app:experts}; the timings themselves are measurements) & \lnm{l1_l2_counts}, \lnm{r25_run_counts}, \lnm{l6_rate_new_runs}, \lnm{l7_rate_originals}, \lnm{l8_runs_22}, \lnm{l9_predicts_14_3}, \lnm{l11_differences}, \lnm{l12_welch_fp16}, \lnm{l12_welch_safety2}, \lnm{l12_welch_guarded}, \lnm{l14_ratio_357}, \lnm{l15_cp_ratio}, \lnm{l15_per_block_includes_one}, \lnm{l16_rates_one_decimal}, \lnm{l17_per_block_201}, \lnm{l19_l21_ranges}, \lnm{l22_l23_predicts_25}, \lnm{l25_rate_experts_64}, \lnm{l25_one_decimal}, \lnm{l27_l30_p_and_6}, \lnm{l32_counts}, \lnm{l34_share_20}, \lnm{l36_l37_check_cost}, \lnm{l38_iteration_costs}, \lnm{r25_19_share_range}, \lnm{l39_throughput}, \lnm{l41_entries} (P4Emp) \\
Numbers derived from the run records at full precision: the row norms and coherences of the replayed head blocks, the guard totals of the search, the condition numbers of failed blocks (ranges, percentiles, median), the runs, steps, events, exposures and rates of Table~\ref{tab:experts} and the rates by number of experts, the 42 guarded events with infinite entries or entries at the largest finite float, the bf16 overshoot and head 2's share of the margin in the recorded replay, and the exact steps at the recorded inputs (App.~\ref{app:mech}, \ref{app:study}, \ref{app:experts}, Table~\ref{tab:experts}) & \lnm{replay_overshoot_record}, \lnm{replay_steps_records}, \lnm{head2_share_record}, \lnm{sided_ranges}, \lnm{guard_totals}, \lnm{larger_cond_range}, \lnm{cond_percentiles}, \lnm{table3_kda}, \lnm{table3_gdn}, \lnm{table3_small_rows}, \lnm{table3_by_experts}, \lnm{expert_cond_median_range}, \lnm{guarded_inf_42} (P4Rec) \\
Numbers that combine several run records: runs, events, blocks, steps, rates, ratios and expected counts of the replication, the replays of the failed blocks, the larger model's events, the rotations of the original replay, the synthetic tests, the runs, events and divergences of Table~\ref{tab:fixes}, the steps, rate and registered test of the follow-up at half the learning rate, and the ranges of throughput with Block Attention Residuals and of the flagged blocks' condition numbers in the runs of Table~\ref{tab:study} (Sec.~\ref{sec:mechanism}, \ref{sec:study}, \ref{sec:consequences}, App.~\ref{app:predictions}, \ref{app:mech}, \ref{app:study}) & \lnm{empd_runs_52}, \lnm{empd_a1_counts}, \lnm{empd_a1_rates}, \lnm{empd_fixes_14_3}, \lnm{empd_larger_rates}, \lnm{empd_larger_ratio}, \lnm{empd_b2_diverged}, \lnm{empd_b3_predicts_25}, \lnm{empd_experts_rate}, \lnm{empd_experts_fixes}, \lnm{empd_u1}, \lnm{replay_e2_counts}, \lnm{replay_e2_sides}, \lnm{replay_e2_fixes}, \lnm{replay_e2_location}, \lnm{larger_guarded_rate}, \lnm{larger_classes}, \lnm{larger_first_two}, \lnm{r9_originals}, \lnm{one_sided_rotations}, \lnm{rotated_1200}, \lnm{synthetic_6912}, \lnm{fixes_table}, \lnm{s6_runs}, \lnm{s6_rate}, \lnm{s6_rate_half_lr}, \lnm{s6_rarer_test}, \lnm{tok_range_t1}, \lnm{cond_range_t1} (P4Cnt) \\
The tests on pretrained blocks from their records: the block counts by model and their sums, the largest overshoots, the expert blocks above half of the margin, the Spearman range, the rotation test, and the median difference over the Gemma~4 pairs (Sec.~\ref{sec:intro}, \ref{sec:limitations}, App.~\ref{app:mech}, Supp.~\ref{app:limits}) & \lnm{c1_table_sums}, \lnm{c1_table_maxima}, \lnm{c1_expert_half}, \lnm{c1_spearman_record}, \lnm{c1_rotations_1415}, \lnm{c1_gemma4_pairs} (P4C1Rec) \\
The joint orthogonalization of a layer's expert output matrices: 5 flagged blocks in 2{,}100 steps against 9 under per-expert orthogonalization, one-sided $p=3473/16384\approx0.21$, and its rate of 2.38 (0.77--5.56) per 1{,}000 steps (Sec.~\ref{sec:experts}, Figure~\ref{fig:synopsis}, App.~\ref{app:experts}) & \lnm{stack_counts}, \lnm{stack_test}, \lnm{stack_rate}, \lnm{stack_location} (P4Stack) \\
In the stacked runs an expert's step grew with its momentum (median correlation 0.92), and the training loss at 700 steps differed by $+0.004$ nats, 95\% interval $-0.017$ to $+0.025$ over three paired seeds (App.~\ref{app:experts}) & \lnm{stack_corr}, \lnm{stack_loss} (P4Stack) \\
No pre-registered run with an fp16 iteration or a 2--5\% safety margin had an event, for heads or experts: 16 runs, 20{,}408 steps (Sec.~\ref{sec:intro}) & \lnm{fp16_margin_no_event} (P4Stack) \\
Half of the six failed unguarded pre-registered runs ended with a normal loss (Sec.~\ref{sec:intro}, \ref{sec:unguarded}) & \lnm{empd_a1_half_silent} (P4Cnt) \\
Every divergence of the unguarded per-head bf16 seeds and of the instrumented unbounded runs came right after a failure, the loss being non-finite from the next step on, and the unbounded runs without a failure did not diverge (Sec.~\ref{sec:intro}, \ref{sec:unguarded}, \ref{sec:consequences}) & \lnm{div_after_failure_perhead}, \lnm{div_after_failure_unb} (P4Div) \\
The replayed traces of Figure~\ref{fig:mech}b: in bf16, head 2 reaches $1.998$ after step 1 and grows at each of steps 3--7; in fp32 it converges; in bf16 the other heads end within $[1.0065,1.0071)$ (Sec.~\ref{sec:mechanism}) & \lnm{trace_shape}, \lnm{trace_overshoot}, \lnm{trace_runaway}, \lnm{trace_converge}, \lnm{trace_escape} (P4Trace) \\
\end{longtable}
\endgroup

\section{Pre-registered predictions}
\label{app:predictions}
Before every round the agent posted quantitative predictions to the project's issue tracker and did not revise them afterwards.
Of the 67 predictions of the architecture search, 39 held, 18 failed, 9 held in part and 1 could not be tested; one of the failures was the prediction that the unbounded-decay variant would diverge again (Appendix~\ref{app:incident}).
Table~\ref{tab:r9pred} scores the 29 predictions of the controlled study and its follow-ups.
The replication of Section~\ref{sec:study} was pre-registered on its own, with twelve predictions (sha256 \texttt{f1d0bf3d}, 29 November 2026, before any of its runs).
Table~\ref{tab:empd} gives their verdicts, decided by the registered rules from the 52 pre-registered runs.
The addenda of 29 November concerned only scheduling, corrections and one extra code check whose numbers are not used (on such protocol repairs see~\citealp{chen2026prepatch}).
Of the four addenda of 1 December, three registered further runs and predictions, each before its data.
This version reports two more seeds of each fix with small experts (Sections~\ref{sec:study} and~\ref{sec:consequences}).
We registered them after the first two runs of each fix had ended without an event.
This version also reports three more seeds of the dense model at half the learning rate (Section~\ref{sec:study}). We registered them after the original seed at that learning rate had ended without an event.
Other jobs ran on the machine of the first of these seeds from 02:35 to 02:52 UTC on 2 December, overlapping the start of its run. Its schedule and stopping rule count steps, not time, so these jobs could change its speed but not its method.
All three diverged right after their first flagged block. Their registered rate of 3.2 flagged blocks per 1{,}000 steps (0.66--9.4) therefore rests on only the 937 steps before they diverged. It cannot be compared with rates over whole runs.
The registered verdict is that the failure occurs at half the learning rate and is not shown to be rarer.
Version~10 added one more optimizer arm for small experts: it orthogonalizes each layer's expert output matrices jointly (Section~\ref{sec:experts}). %
The tests on pretrained blocks (Appendix~\ref{app:search}) were pre-registered too (sha256 \texttt{d8427325}, 30 November 2026, before any measurement; addenda only fixed code): no block was flagged, the coherence prediction failed and the rotation prediction held, the expert-width prediction was inconclusive, and the prediction that output blocks overshoot more than input blocks failed for Gemma~4 (Appendix~\ref{app:mech} and Section~\ref{sec:limitations}).

\begin{table}[ht]
\caption{The twelve pre-registered predictions of the replication and their verdicts (unguarded runs unless a guard is named; rates are flagged blocks per 1{,}000 steps).}
\label{tab:empd}
\centering
\small
\begin{tabular}{p{0.50\linewidth}p{0.15\linewidth}p{0.25\linewidth}}
\toprule
prediction & verdict & result \\
\midrule
Per-head bf16: at least 5 of 8 runs diverge & partial & 3 of 8 diverged, 6 of 8 failed \\
fp16, fp32 with TF32, full-matrix, 2\% and 5\%: no flagged block in 11 runs & confirmed & 0 (14.3 expected) \\
fp16, 2\% and the guard within 0.004 nats of the fp32 iteration & not held & $+0.008$, $+0.009$, $-0.002$ \\
Guarded, 2.4 times the size against the original size on the same schedule: rate ratio at least 2.5, lower bound above 1 & confirmed & 3.6 (1.5--10.0) \\
2.4 times the size: at least 3 of 4 runs diverge, median step at most 400 & not held & 4 of 4, median 550 \\
2.4 times the size: no flagged block with fp16, 2\%, full-matrix, 5\% or the quintic & confirmed & 0 (25 expected) \\
Experts at equal total width: 64 hidden units at least 2.0, and more than 256 & confirmed & 4.3 against 0 \\
Experts with 64 hidden units: no flagged block with fp16 or 2\% & confirmed & 0 (6.0 expected) \\
Unbounded decay: every divergence follows a failure, the other runs train normally & confirmed & 1 divergence; 3 normal \\
Replays: the failures reproduce as they are, not under random rotations & confirmed & 55 of 55; 0 of 5{,}600 \\
Cost: the check at most 1\% of a step, an SVD at most 10\,ms & not confirmed & 0.73\%; 34.6\,ms \\
Location: KDA query/key blocks (dense) and expert output blocks & held & 47 of 47; 9 of 9 \\
\bottomrule
\end{tabular}
\end{table}

\begin{table}[ht]
\caption{Predictions for the controlled study and its follow-ups, each written before the runs it concerns: 29 predictions (two rows merge two each), of which 24 held, 4 failed and 1 held in part. In the rows, ``diverges'' and ``trains'' refer to runs without a guard unless an SVD guard is named.}
\label{tab:r9pred}
\centering
\small
\begin{tabular}{p{0.58\linewidth}p{0.36\linewidth}}
\toprule
prediction & outcome \\
\midrule
Per-head bf16 without guard: at least 2 of 3 seeds have an event, at least 1 blows up or diverges & $\checkmark$ (all three diverged) \\
Full-matrix bf16: no events & $\checkmark$ \\
Per-head with fp32 iteration: no events & $\checkmark$ \\
SVD guard: 1--5 recomputations per run, final loss within 0.004 of event-free runs & partial (0 and 1; loss $\checkmark$) \\
Events only in blocks with condition number $\geq 10^{3}$; KDA query/key blocks worst-conditioned & $\times$ ($10^{2.4}$--$10^{2.8}$; second half held) \\
Unbounded decay: diverges without guard, trains with guard & $\checkmark$ (step 94; guarded run: no event, 3.3280) \\
Synthetic stress: bf16 diverges only at condition numbers $\geq 10^{3}$, fp32 never & $\times$ (bf16 never) \\
\midrule
Newton--Schulz quintic (5 steps), no guard: no event & $\checkmark$ \\
Safety factor 5\%, no guard: no event & $\checkmark$ \\
Pre-norm KDA hybrid without Block Attention Residuals: an event in at least 1 of 2 seeds, fewer than with them & $\checkmark$ (1 silent event) \\
Unbounded decay with fp32 iteration: trains & $\checkmark$ \\
Unbounded decay with full-matrix Muon: trains & $\checkmark$ \\
Gated DeltaNet instead of KDA, no guard: no event & $\checkmark$ \\
Safety factor 2\%, no guard: no event (three seeds) & $\checkmark$ \\
fp16 iteration, no guard: no event in three seeds, final loss within 0.004 of the fp32 runs & $\checkmark$ \\
fp16 replay of the saved update: no divergence, as is or rotated & $\checkmark$ \\
Learning rate $2\times10^{-3}$, no guard: at least one event & $\times$ (none; three later registered seeds diverged, Table~\ref{tab:fixes}) \\
\midrule
Larger model, SVD guard (two seeds): at least one event & $\checkmark$ (11) \\
Larger model: all events in KDA query/key blocks & $\times$ (one in a value block) \\
Larger model: at least the 12-layer rate of 0.61 events per 1{,}000 steps & $\checkmark$ (5.8) \\
Larger model, two more guarded seeds: at least one event in total & $\checkmark$ (7) \\
Larger model, per-head bf16 without guard: an event in at least one of two seeds & $\checkmark$ (both diverged) \\
Larger model, fp16 iteration without guard: no event & $\checkmark$ \\
Larger model, full-matrix Muon without guard: no event & $\checkmark$ \\
Larger model, 2\% safety factor without guard: no event (two seeds) & $\checkmark$ \\
Larger model, fp16 iteration, second seed: no event & $\checkmark$ \\
Larger model, 5\% safety factor without guard: no event & $\checkmark$ \\
\bottomrule
\end{tabular}
\end{table}

\section{The mechanism in detail}
\label{app:mech}
\paragraph{Muon and Polar Express.}
For a matrix parameter with momentum $M$, Muon~\citep{jordan2024muon} applies the update $-\eta\, s\, O$, where $O$ approximates the polar factor $\mathrm{polar}(M)=UV^\top$ of the reduced singular value decomposition $M=U\Sigma V^\top$.
The scale $s=0.2\sqrt{\max(m,n)}$ for an $m\times n$ block lets one learning rate serve Muon and AdamW~\citep{liu2025muonscalable}.
Our implementation computes $O$ with an odd matrix polynomial iteration, $X_{k+1} = a_k X_k + (b_k A_k + c_k A_k^2) X_k$ with $A_k = X_k X_k^\top$, started from $X_0 = M / (1.01\,\|M\|_F)$, whose singular values are at most $1/1.01$.
In exact arithmetic each step keeps the singular vectors and maps every singular value $\sigma$ of $X_k$ to $p_k(\sigma) = a_k\sigma + b_k\sigma^3 + c_k\sigma^5$, which is positive for every $\sigma>0$ (Appendix~\ref{app:lean}).
Polar Express~\citep{amsel2025polar} chooses $(a_k,b_k,c_k)$ as the minimax-optimal odd quintic on a design interval $[\ell_k,u_k]$, meant to contain the singular values after step $k-1$ (on $[0.02\,u_k,u_k]$ while $\ell_k<0.02\,u_k$, and then rescaled so that its values at $\ell_k$ and $u_k$ add up to 2: the cushion of the reference implementation).
The reference implementation propagates the intervals as $\ell_{k+1}=p_k(\ell_k)$ and $u_{k+1}=2-\ell_{k+1}$, and it evaluates each polynomial at $\sigma/1.01$, which leaves a 1\% safety margin for rounding.
In exact arithmetic, each of the first four steps maps its design interval into the next one (Appendix~\ref{app:lean}). The classical cubic Newton--Schulz iteration is likewise guaranteed to converge only when every singular value is below $\sqrt3$, and is therefore applied to a normalized input~\citep{bernstein2025modulans}. The finite-precision stability of such iterations has been studied for decades~\citep{nakatsukasa2012backward}, and the cushion of Polar Express is inspired by that analysis~\citep{amsel2025polarexpresscode}.
We use its defaults ($\ell_0=10^{-3}$, $u_0=1$, safety factor $0.01$, cushion $0.02$) and the first eight of its ten steps ($k=0,\dots,7$), with the matrix products in bf16.
Other iterations include Muon's original quintic, which we call the Newton--Schulz quintic: a tuned form of the classical Newton--Schulz iteration~\citep{kovarik1970orthonormality,bjorck1971orthogonal,higham2008functions} that repeats the coefficients $(3.4445, -4.7750, 2.0315)$ and by design does not converge to the polar factor~\citep{jordan2024muon}. Others use Chebyshev-type coefficients~\citep{grishina2025chebyshev} or polynomial circuits~\citep{du2026polarswitch}.

\paragraph{Scale invariance of normalized projections.}
KDA passes the query and key of each head through a short causal convolution and a Swish (SiLU) activation and then normalizes them, $\hat q_t = \mathrm{Swish}(z_t)/\|\mathrm{Swish}(z_t)\|$ with $z_t$ the convolution of $W_h x$ at position $t$, before the delta-rule recurrence~\citep{kimilinear,kimik3}; the reference implementation that we use does the same~\citep{yang2024fla}.
Our Lean statements of exact invariance are about the simpler map without the convolution and the activation, $\hat q_t = W_h x_t/\|W_h x_t\|$.
That map is invariant to the scale of each head block $W_h$: multiplying $W_h$ by $10^{20}$ changes nothing downstream until a product overflows.
With the activation the head is not exactly scale-invariant (\lnm{swish_head_not_invariant}), but it approaches an invariant limit: the convolution has no bias, so the block $cW_h$ with $c>0$ gives $cz_t$, and if $\max(z_t,0)\neq0$, its head $\mathrm{Swish}(cz_t)/\|\mathrm{Swish}(cz_t)\|$ lies within $2\sqrt{d_h}/(e\,c\,\|\max(z_t,0)\|)$ of $\max(z_t,0)/\|\max(z_t,0)\|$, which does not depend on $c$ (\lnm{kda_head_blown_up} for the convolution of our code, \lnm{blown_up_head} for any linear map before the activation; Appendix~\ref{app:lean}).
For a scale-invariant parameter the gradient at $cW_h$ is the gradient at $W_h$ divided by $c$, so the scale of the weights sets the effective learning rate~\citep{vanlaarhoven2017l2,arora2019autorate}, as weight normalization makes explicit by decoupling length and direction~\citep{salimans2016weightnorm}; with momentum the effective steps of scale-invariant weights shrink even faster~\citep{heo2021adamp}.
An update that changes $W_h$ by at most $\epsilon$ in operator norm moves $\hat q_t$ by at most $2\epsilon\|x_t\|/\|W_h x_t\|$, and with an exact polar factor Muon's update has an operator norm of at most $\eta s$ (all three statements are proved in Lean for the map without convolution and activation; Appendix~\ref{app:lean}).
When a block has grown by a factor of $10^{20}$, this bound on how far one step can move its head shrinks by the same factor: the head stops learning.
With the activation, once $c\,\|\max(z_t,0)\|>\sqrt{d_h}/e$, an update moves the head of $cW_h$ by $O(1/c)$ as well (\lnm{kda_head_frozen}).
In our runs such a corrupted head was \emph{silent}: the size of the blow-up never reached the loss, the loss curve showed nothing, and only the weights showed the damage.

\begin{figure}[t]
\centering
\includegraphics[width=\linewidth]{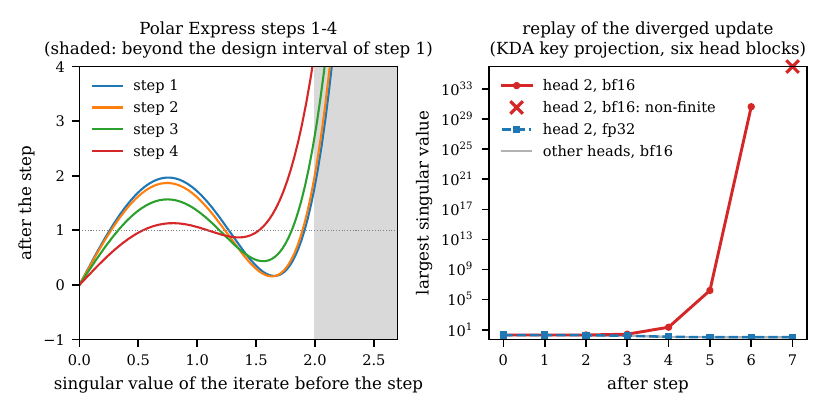}
\caption{\textbf{Left:} Polar Express steps 1--4 as maps of a single singular value. Shaded: values above the upper end of the design interval of step 1. Beyond its interval each of steps 1--3 rises steeply. \textbf{Right:} largest singular value of the iterate after each step of the replay of a saved update (a KDA key projection, six head blocks). In bf16, head 2 overshoots at step 1 (1.998 instead of 1.965), grows past $10^{30}$ after step 6 and is non-finite after step 7 (cross at the top); in fp32 the same block converges to 1.}
\label{fig:mechanism}
\end{figure}

\paragraph{The design interval has a steep edge.}
The composition deliberately pushes some singular values close to the upper edge of the next design interval.
In exact arithmetic, step 0 maps $[0,1]$ to values up to about $1.9917$, just below $u_1=1.9918$, and step 1 maps $[0,u_1]$ to values up to about $1.9660$, just below $u_2=1.9664$; step 2 is designed for $[0.0336, 1.9664]$, and its 1\% margin lets it accept values up to $1.01\,u_2=1.986$.
Each of the first four steps maps the end of its margin, $1.01\,u_k$, to just below the next design edge $u_{k+1}$.
Beyond the margin each early step is steep: a value $\delta$ above $1.01\,u_k$ lands at least $11.9\delta-0.0004$ (step 1), $11.5\delta-0.0014$ (step 2) or $8.2\delta-0.0042$ (step 3) above $u_{k+1}$ (Appendix~\ref{app:lean}).
A value that passes the end of the margin by $\delta$ thus leaves the next design interval by roughly ten times $\delta$.

\paragraph{bf16 rounding is the trigger.}
In the replay (Figure~\ref{fig:mechanism}, right), the largest singular value of head 2 after step 1 was $1.998$ in bf16 and $1.965$ in fp32.
Exact arithmetic cannot produce the bf16 value: steps 0 and 1 keep every singular value of a normalized matrix below $1.9661$ (Appendix~\ref{app:lean}).
The bf16 rounding error of $0.033$ exceeds the margin of $0.020$ between $1.966$ and $1.986$, so the value lies beyond what step 2 accepts.
One such overshoot is enough.
In exact arithmetic, any singular value of at least $1.991$ that enters step 2 is at least $10^{39}$ after step 7, beyond the largest finite bf16 and fp32 numbers (Appendix~\ref{app:lean}).
The replay follows the exact polynomials closely: applied to the value observed before each step, they give $p_3(1.979)=2.50$, $p_4(2.545)=21.6$, $p_5(21.54)=1.65\times10^{6}$ and $p_6(1.658\times10^{6})=4.47\times10^{30}$, against observed values of $2.54$, $21.5$, $1.66\times10^{6}$ and $4.48\times10^{30}$; the gaps, of up to 2\%, come from the rounding of each step.
The same block converged in fp32, and also in fp16, which keeps three more significand bits than bf16.
In fp16 its largest singular value after step 1 was $1.964$, and the final accuracy over the six blocks and their rotations (below) was close to that of fp32 (median $\max|\sigma-1|$ of $0.0050$ against $0.0044$).
With a 2\% safety factor the bf16 replay of the block converged as well, with a final accuracy even slightly better than with 1\% (median $\max|\sigma-1|$ of $0.0045$ against $0.0069$).
Safety factors of 5\% and 10\% also prevented the failure, at a moderate cost in accuracy ($0.009$ and $0.017$).

\paragraph{Why a 1\% margin is thin in bf16.}
Near the upper edges of the early design intervals the three terms of $p_k$ are large and cancel.
At the end of the margin, $1.01\,u_k$, the sum of their absolute values, $|a_k\sigma|+|b_k\sigma^3|+|c_k\sigma^5|$, is about 25 times the result for steps 0--2 and about 22 times for step 3; for step 2 the terms are $7.80$, $-22.36$ and $16.43$, which add up to $1.87$.
This ratio is the condition number of evaluating $p_k$ at $\sigma$~\citep{langlois2006horner}. We model rounding by a relative error of at most $u$ in each of the three terms; under this model a step is off by at most $u$ times this ratio times its value, the standard rounding-error bound for a sum~\citep{higham2002accuracy} (Appendix~\ref{app:lean}).
The bf16 format keeps 8 significand bits, a unit roundoff of $u=2^{-8}\approx0.4\%$, so near the edge a step can be off by about $25\times0.4\%\approx10\%$, ten times the safety factor. With fp16's unit roundoff of $2^{-11}$ the same bound is about $1.2\%$, as for matrix products in TF32, which round their inputs to the same precision, and in full fp32, with a unit roundoff of $2^{-24}$, it is below $2\times10^{-6}$.
The bound is a worst case: under the model it is reached when the errors of the three terms all push the same way (Appendix~\ref{app:lean}), and in a matrix we expect this to require rounding errors of the matrix products that line up with one singular direction.
For a dense block whose singular vectors are spread over many coordinates we expect the errors to largely cancel along any singular direction, as probabilistic rounding-error analysis predicts for errors of random sign~\citep{higham2019probabilistic}, so that the typical error is far below the bound and the 1\% margin suffices; biased errors, in contrast, accumulate faster~\citep{bhola2024rounding}. The next paragraph tests this expectation.

\paragraph{The overshoot depends on orientation, not on conditioning.}
The replayed block has a condition number of only $10^{2.87}$, and the blocks that diverged in the original runs of the controlled study (Section~\ref{sec:study}) had $10^{2.4}$--$10^{2.8}$.
To test whether conditioning alone suffices, we ran the iteration on synthetic matrices with random singular vectors: three shapes ($64\times768$, $128\times768$, $768\times768$), three spectral shapes and six condition numbers from $10$ to $10^{6}$, 64 matrices per setting, each in bf16 and in fp32 (6{,}912 runs).
None diverged.
We then replayed the six real blocks after multiplying each by 200 random orthogonal matrices on both sides, which keeps every spectrum (exactly in exact arithmetic, up to rounding in the replay) but changes the coordinates: none of the 1{,}200 rotated blocks diverged, while head 2 in its original orientation did.
In the pre-registered replication, across 55 failures from 24 runs, the same blocks under random rotations, which keep their spectra, were flagged in 0 of 5{,}600 trials, against 55 of 55 as they were (Appendix~\ref{app:predictions}).
In exact arithmetic no orientation can fail: the iteration commutes with orthogonal changes of coordinates on both sides, so a rotated block has the rotated iterates and the same singular values; the eight steps leave every singular value of a normalized block at most $0.9999976$; and an iterate whose singular values are at most $1.5$ has no entry above $1.5$ in any orientation (Appendix~\ref{app:lean}).
The dependence on orientation is thus a property of the rounding.
In bf16, each entry is rounded on its own; our hypothesis is that when a block's dominant singular directions are aligned with a few coordinates, the errors of the matrix products add up along those directions instead of averaging out. The principle is known from quantization: rounding error is smaller when the important directions are unaligned with the coordinate axes, which multiplication by random orthogonal matrices on both sides ensures~\citep{chee2023quip}. In low-precision training, rotations help when they match the outlier pattern of the operands~\citep{ashkboos2025halo,kim2026adahop}, and biased rounding errors can compound until training fails~\citep{qiu2025lowprecision}. What we add is that the same dependence on orientation appears to decide whether the bf16 orthogonalization diverges.
An exploratory follow-up, not pre-registered, locates the relevant coordinates.
Rotating only the 128-dimensional head side of head 2 removed the divergence in all 300 trials, whereas rotating only the 768-dimensional input side left it in 57 of 300 (two independent draws, 42 of 200 and 15 of 100): what matters is the alignment with the head's own query or key dimensions.
The pre-registered replays confirmed this for all 47 failed query and key blocks: rotating only the head side removed the failure in all 4{,}700 trials, whereas rotating only the input side left it in 953 of 4{,}700 (20\%). On replay, an fp16 iteration, an fp32 iteration with or without TF32, a 2\% or 5\% safety factor and the quintic each removed the failure from all 56 failed blocks.
All six heads of this projection concentrate their momentum on a few of those dimensions: the largest row norm is 11--31 times the mean (2.0--2.7 after a random rotation), and the coherence of the top left singular vector $u_1$, $m\max_i u_{1i}^2$ ($m$ times its largest leverage score;~\citealp{drineas2012coherence}), is 60--117 (5--10 after a rotation).
Only head 2 diverged, so this concentration appears necessary but not sufficient.
We also measured overshoots in blocks of pretrained models (Supplement~\ref{app:limits}), as the share of the next step's margin that the bf16 value uses, $(\sigma-M_k)/(E_k-M_k)$, where $M_k$ is the largest value that step $k$ produces in exact arithmetic from inputs within its margin and $E_k=1.01\,u_{k+1}$ ends the margin of the next step. By this measure, head 2 used 158\% after step 1.
In pretrained models, the coherence of a block did not predict its overshoot (Spearman correlations from $-0.23$ to $+0.22$ in eight models), although two-sided random rotations lowered the overshoot of 1{,}415 of 1{,}516 selected blocks whose overshoot used more than a quarter of the margin (93\%). We selected at most 120 blocks with the largest overshoot for each model and kind of input (weights and updates, or gradients and momenta).
We do not know why the query and key momenta of KDA concentrate on few head dimensions; Supplement~\ref{app:limits} lists hypotheses.

\begin{figure}[t]
\centering
\includegraphics[width=0.55\linewidth]{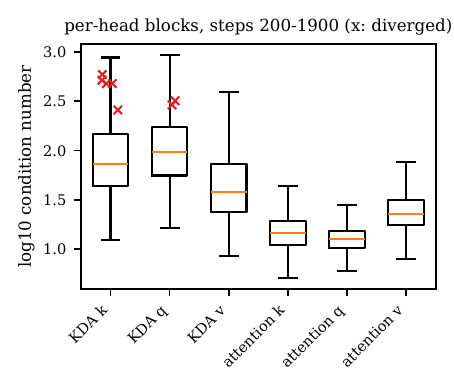}
\caption{Condition numbers of per-head momentum blocks entering the orthogonalization (per-head runs of the controlled study, every 100 steps from step 200), by layer (KDA or softmax attention) and projection (query q, key k, value v). Crosses: blocks that diverged.}
\label{fig:conditioning}
\end{figure}

\paragraph{Which blocks diverge.}
In the 12-layer model, all events whose location we recorded (those of the controlled study and the five updates undone by the training-loop guard) were in query or key projections of KDA layers, never in value or output projections, softmax-attention projections or dense feed-forward layers; in the larger model, one of 18 events was in a KDA value projection.
In the pre-registered runs, all 47 flagged blocks of the dense models were in query or key projections of KDA layers, and all 9 flagged blocks of the per-expert mixture-of-experts runs were in expert output blocks.
The diverged blocks were not the worst-conditioned ones (Figure~\ref{fig:conditioning}: condition numbers of per-head blocks by parameter class).
The blocks that diverged lie between the 77th and the 94th percentile of the condition numbers of the KDA query and key blocks logged every 100 steps from step 200 of the same run ($10^{2.4}$--$10^{2.8}$, against maxima of $10^{3.0}$--$10^{3.6}$): worse-conditioned blocks were orthogonalized without an event, as Section~\ref{sec:mechanism} leads one to expect.

\section{The controlled study in detail}
\label{app:study}
\paragraph{Setup.}
We train the KDA 3:1 hybrid with Block Attention Residuals (the configuration in which the $10^{23}$ block appeared) for 0.5B tokens (1{,}907 steps) at a learning rate of $4\times10^{-3}$.
The guard used in the later runs of the search flags every block whose iterate has a non-finite entry or an entry above $1.5$ and recomputes $UV^\top$ for that block by an fp32 singular value decomposition (SVD); the SVD runs only when a block is flagged, and we call this guard the SVD guard.
In exact arithmetic it would never fire: the eight steps leave every singular value of a normalized block at most $0.9999976$, so no entry of the iterate exceeds 1, and an exact polar factor has no entry above 1 either (Appendix~\ref{app:lean}).
``No guard'' means that flagged blocks are only logged and are applied as computed, as in a plain trainer.
In the training runs, the ``fp32'' iteration stores and accumulates in fp32, but our trainer lets the A100 round the inputs of its matrix products to TF32, whose unit roundoff is that of fp16; the replays of Section~\ref{sec:mechanism} use full fp32.
Every 100 steps we log the condition number of every block that enters the orthogonalization.

\begin{table}[t]
\caption{Controlled study (KDA 3:1 + Block Attention Residuals, 0.5B tokens). Events are orthogonalization divergences (a block with an entry above 1.5 or a non-finite entry); ``silent'' events left finite, blown-up weights and training went on. After each of the other events the training loss was non-finite from the next step on (``diverged at step''), and the run stopped after three non-finite steps. The fp32 iteration uses TF32 matrix products; the SVD guard recomputes flagged blocks by an fp32 singular value decomposition.}
\label{tab:study}
\centering
\small
\begin{tabular}{llllll}
\toprule
Muon & iteration & guard & seed & events (step) & outcome, final val loss \\
\midrule
per-head & bf16 & none & 0 & 1 (1100) & diverged at step 1101 \\
per-head & bf16 & none & 1 & 1 (373) & diverged at step 374 \\
per-head & bf16 & none & 2 & 3 (200 silent, 367 silent, 658) & diverged at step 659 \\
per-head & fp32 & none & 0, 1 & 0, 0 & 3.2891, 3.2900 \\
full-matrix & bf16 & none & 0, 1 & 0, 0 & 3.2921, 3.2899 \\
per-head & bf16 & SVD & 0, 1 & 0, 1 (171, fixed) & 3.2904, 3.2926 \\
\midrule
\multicolumn{6}{l}{\emph{KDA without decay lower bound (pre-norm residual, learning rate $2\times10^{-3}$)}} \\
per-head & bf16 & none & 0 & 1 (93) & diverged at step 94 \\
per-head & bf16 & SVD & 0 & 0 & 3.3280 \\
\bottomrule
\end{tabular}
\end{table}

\begin{figure}[t]
\centering
\includegraphics[width=\linewidth]{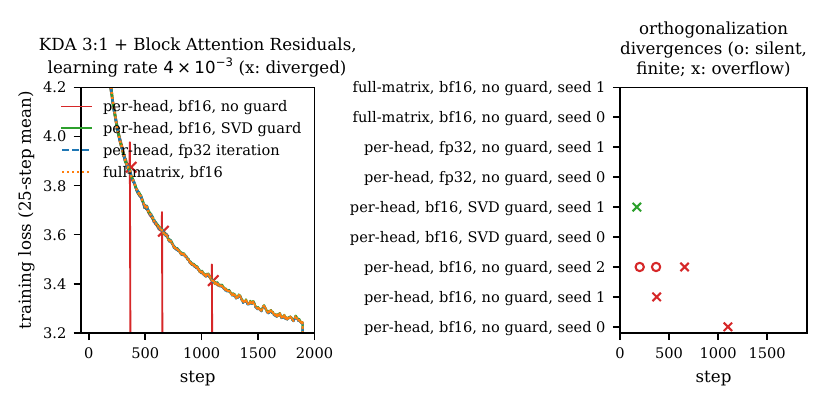}
\caption{\textbf{Left:} training loss in the controlled study; crosses mark runs that diverged. \textbf{Right:} orthogonalization divergences per run (open circles: silent events, blow-ups that stayed finite and left training running; crosses: overflow).}
\label{fig:training}
\end{figure}

\paragraph{Results.}
Without a guard, all three per-head bf16 runs of the original study diverged, at steps 374, 659 and 1{,}101 (Table~\ref{tab:study}, Figure~\ref{fig:training}).
In seed 2 the first two events were silent: the orthogonalized updates of key blocks of layers 6 and 9 (counting from 0) had entries of $4.3\times10^{3}$ and $4.4\times10^{26}$, training went on normally for almost 300 steps, and the final weights still contain a key projection with entries of $8\times10^{24}$.
In a pre-registered replication with eight more seeds (Appendix~\ref{app:predictions}), the failure was rarer: without guards, the orthogonalization failed in 9 of 11 seeds (6 of 8 pre-registered) and training diverged in 6 of 11 (3 of 8 pre-registered), at 0.55 flagged blocks per 1{,}000 steps (0.20--1.20) in the eight new runs against 2.34 (0.76--5.47) in the three original seeds.
In three of the eight pre-registered unguarded runs the failure was silent: training finished with a normal loss while a query or key projection held entries up to $2.1\times10^{20}$.
With fp32 iterations or full-matrix Muon, no event occurred in 7{,}628 steps of the original study; in all, an fp32 iteration with TF32 products, an fp16 iteration, full-matrix Muon and a 2--5\% safety factor had no event in 22 runs (11 pre-registered, where the unguarded rate predicts 14.3).
With the guard, one of the two runs needed one recomputation.
In the original study, the final losses of the three conditions without divergence lie within 0.004 of each other, about the spread between seeds. In the pre-registered replication, the fp16 iteration and the 2\% safety factor ended 0.008 and 0.009 nats above the fp32 iteration and the guarded runs 0.002 below, and with two or three seeds per arm these differences are not distinguishable from zero.
Throughput did not depend on the condition (104--106K tokens/s with Block Attention Residuals; in the event-free runs of the replication 104.2--105.6K, within 1.4\%).
In the pre-registered benchmark, the check for flagged blocks costs 18.1\,ms per optimizer step (0.73\% of a training step), 27.4\,ms (0.65\%) at 2.4 times the size and 32.5\,ms (0.54\%) with 128 experts of 64 hidden units, and recomputing a flagged projection by SVD 34.6\,ms. An fp16 iteration added 1.0\,ms and an fp32 iteration with TF32 products 1.6\,ms to a 121.2\,ms optimizer step, whereas full fp32, without TF32, made it 1.86 times as long.
With larger matrices or smaller batches the iteration's share of the step time grows, and with it the cost of full fp32.
GPU training is not bitwise deterministic, so events do not recur at the same step: the guarded and unguarded runs with the same seed had their events at different steps, or none.

Over all guarded runs of the search, the guard fired 11 times in 25{,}892 steps of 11 KDA runs with per-head Muon, and never in 22{,}887 steps of KDA runs with full-matrix Muon or in 40{,}637 steps of runs without KDA (among them 5{,}721 steps of Gated DeltaNet hybrids with per-head Muon).
Block Attention Residuals raise the rate but are not required: KDA runs with them had 7 events in 11{,}443 steps (3 runs), the other KDA runs 4 in 14{,}449 steps (8 runs).

\paragraph{A larger model.}
To check that the failure is not tied to the scale of our search, we trained a 16-layer KDA hybrid with $d=1024$ and Block Attention Residuals (8 KDA heads of 128 dimensions, so query and key blocks of $128\times1024$; 226M non-embedding parameters, 2.4 times the 94M of the 12-layer hybrid) for 0.25B tokens (953 steps) at the same learning rate.
With the SVD guard, four seeds had 8, 3, 1 and 6 events in their 953 steps: 4.7 per 1{,}000 steps (95\% Poisson interval 2.8--7.5).
In the pre-registered replication, four more guarded seeds had 5.2 events per 1{,}000 steps (20 in 3{,}812 steps), and five guarded seeds of the 12-layer model on the same 0.25B-token schedule had 1.5 (7 in 4{,}765 steps): at 2.4 times the size and the same schedule, the failure was 3.6 times as frequent per step (1.5--10.0).
Per query or key block the factor is 2.0 (0.82--5.62, an interval that includes 1), since the larger model has 192 query and key head blocks in its KDA layers and the smaller one 108.
Seventeen of the 18 events were in query or key blocks of KDA layers and one in a KDA value block, which is not normalized, so normalization cannot hide such an event. The diverged blocks again had moderate condition numbers ($10^{2.1}$--$10^{3.5}$).
Without the guard, all six per-head bf16 runs at this size diverged (four of four pre-registered), at steps 74 to 795; in two of the pre-registered runs, five earlier failures were silent for 200 to 554 steps.
The cheap fixes held at this size: fp16 iterations, full-matrix Muon, a 2--5\% safety factor and the Newton--Schulz quintic had no event in 11 runs (5 pre-registered, where the guarded rate predicts 25).
Final losses varied by up to 0.042 across seeds at this short schedule, so at this size we compare event counts only.

\paragraph{Other fixes and explanations.}
Table~\ref{tab:fixes} lists further runs without any guard.
Every change that widens the margin or shrinks the rounding error avoided the failure: a larger safety factor, an fp16 iteration, and the Newton--Schulz quintic.
The quintic maps $[0.68, 1.14]$ into itself, and its only fixed point above 1, near $1.264$, repels and lies at least 10\% above that band (Appendix~\ref{app:lean}); the price is a much less accurate polar factor (median $\max|\sigma-1|$ of $0.32$ in the replay).
In the original study, neither the fp16 iteration nor the 2\% safety factor changed the final loss by more than the seed noise (for the replication, see the Results paragraph): the fp16 iteration (mean of three seeds 3.2903) and the 2\% factor (3.2898) match the fp32 iteration (3.2896).
None of these fixes slowed training at this scale, and the fp16 iteration needs no new coefficients.
Halving the learning rate gave no event in the original seed, against our prediction.
Yet the failure still occurred at that learning rate: all three further registered seeds diverged (first flagged blocks at steps 85, 157 and 692).
The registered one-sided test gives no sign that halving the learning rate makes the failure rarer ($p = 0.994$).
Block Attention Residuals are not required: one of two pre-norm KDA runs had an event, which stayed silent (Section~\ref{sec:consequences}).
A Gated DeltaNet hybrid, whose queries and keys are also $\ell_2$-normalized, had no event, in line with the 5{,}721 event-free guarded steps of such hybrids in the search; we do not know what makes the KDA query and key momenta more prone to the failure.

\begin{table}[t]
\caption{Further runs without any guard (0.5B tokens; KDA 3:1 + Block Attention Residuals at a learning rate of $4\times10^{-3}$ unless noted). Events as in Table~\ref{tab:study}; final losses are for runs that did not diverge. At $2\times10^{-3}$, the last three runs were registered after the first had ended without an event (Appendix~\ref{app:predictions}). The fp32 iteration uses TF32 matrix products.}
\label{tab:fixes}
\centering
\small
\setlength{\tabcolsep}{4pt}
\begin{tabular}{lcccl}
\toprule
change from per-head bf16 (Table~\ref{tab:study}) & runs & with events & diverged & final val loss \\
\midrule
none (Table~\ref{tab:study}) & 3 & 3 & 3 & -- \\
safety factor 2\% instead of 1\% & 3 & 0 & 0 & 3.2889, 3.2928, 3.2877 \\
safety factor 5\% & 1 & 0 & 0 & 3.2936 \\
Newton--Schulz quintic, 5 steps & 1 & 0 & 0 & 3.2932 \\
fp16 iteration & 3 & 0 & 0 & 3.2922, 3.2909, 3.2876 \\
learning rate $2\times10^{-3}$ & 4 & 3 & 3 & 3.2988 \\
pre-norm instead of Block Attention Residuals & 2 & 1 (silent) & 0 & 3.3163, 3.3201 \\
Gated DeltaNet instead of KDA & 1 & 0 & 0 & 3.3032 \\
\midrule
\multicolumn{5}{l}{\emph{KDA without decay lower bound (pre-norm residual, learning rate $2\times10^{-3}$)}} \\
per-head bf16 (Table~\ref{tab:study}) & 1 & 1 & 1 & -- \\
fp32 iteration & 1 & 0 & 0 & 3.3275 \\
full-matrix Muon, bf16 & 1 & 0 & 0 & 3.3275 \\
\bottomrule
\end{tabular}
\end{table}

\paragraph{A false architectural effect.}
The KDA variant without the decay lower bound produced a non-finite loss at step 95 in the original screen and at step 94 in the controlled study.
In the controlled study the cause is visible: a key-projection block diverged in the orthogonalization at step 93, and the loss was non-finite from the next step on; the original screen was not instrumented, but its loss became non-finite at almost the same step.
Runs of the unbounded variant without such an event trained normally: the rerun in the search reached 3.3266 and the guarded run of the controlled study, which had no event, 3.3280, against 3.3287 for the bounded variant in the same setting.
With fp32 iterations or with full-matrix Muon, the unbounded variant also trained without any event, to 3.3275 in both cases.
In four more pre-registered runs of the unbounded variant, the one divergence came right after an orthogonalization failure, and the three runs without one trained normally (3.3278, 3.3295, 3.3289).
Had we not instrumented the optimizer, the search would have reported that the decay lower bound of Kimi K3 is required for stable training. After a broad evaluation of Transformer modifications, one study conjectured that architectural gains may depend strongly on implementation details~\citep{narang2021transformer}; here the detail was a floating-point failure of the optimizer.
The trained weights point the other way: in the bounded model only a small fraction of the decay channels sit at the bound.
So does the mathematics of the layer, in exact arithmetic. With $\ell_2$-normalized keys and a write strength $\beta\in[0,2]$, the transition $I-\beta kk^\top$ of a delta-rule step has its eigenvalues in $[-1,1]$~\citep{grazzi2025negative,siems2025deltaproduct}, and KDA's transitions stay non-expansive for this range of $\beta$~\citep{siems2026complexkda}. Hence a delta-rule step grows each column of the state by at most $\beta$ times its value entry, for every decay in $[0,1]$ (Appendix~\ref{app:lean}), so the bound is not needed to keep the state from blowing up: each column stays within its initial norm plus the accumulated writes.

\paragraph{A missing cell and silent corruption.}
In the factorial over mixers and residual schemes, the cell that combines KDA, Block Attention Residuals and GatedNorm diverged at step 322.
With the guard it trained normally and was among the better cells ($-0.055$ nats relative to the baseline).
Silent corruption, in contrast, had little effect on the loss: the KDA run with Block Attention Residuals and a $10^{23}$ key block reached 3.2923, its guarded rerun 3.2940.
In the cleanest case (Table~\ref{tab:fixes}), a pre-norm KDA run whose layer-1 key block was blown up at step 59 (its final weights still hold entries of $7\times10^{30}$) trained for another 1{,}848 steps with an unremarkable loss curve and finished 0.004 above its sibling seed.
Silent corruption matters for other reasons: a frozen head biases any analysis of the trained weights, and a later overflow can end the run.

\paragraph{A checklist.}
(1) Log orthogonalization failures: in exact arithmetic neither the final iterate of a normalized block nor an exact polar factor has an entry above 1, so a flagged block is a floating-point failure, and the check costs one reduction per block (0.54--0.73\% of a training step in our three models).
(2) Audit the final weights for outliers; for normalized projections the loss can hide them. Updates of bounded spectral norm bound how far the weights can move~\citep{bernstein2024modular,chen2025muonconstraint,glentis2026muongs}, and we turn this into an audit threshold. In exact arithmetic, if each block takes its own Muon step with our eight Polar Express steps, as in our code, and the weight decay $\lambda$ satisfies $\eta_t\lambda\le1$, then after $T$ steps a block has moved at most $(0.9999976\,s+\lambda\|W_0\|)\sum_{t<T}\eta_t$ from its initial value $W_0$ in operator norm (Appendix~\ref{app:lean}), so a block that has moved farther is a floating-point failure.
(3) Before attributing a divergence to an architecture, rerun it with a more precise orthogonalization (an fp32 SVD or an fp32 iteration).
(4) Prefer full-matrix Muon unless per-head updates are known to help. In our screens full-matrix Muon was better by 0.010 nats on the baseline and by 0.002 (comparable to the seed noise) on the KDA hybrid. Elsewhere, per-head blocks gave more stable training at larger scales in Kimi K3 and a lower loss in Qwen3.8-Next~\citep{kimik3,qwen38next}; in our earlier study, orthogonalizing the query, key and value projections separately gave the whole improvement that block-wise variants bring~\citep{sengupta2026equal}, and \citet{zhang2026groupmuon} found that groups of heads can do better than both a fused query-key-value matrix and single heads. Experts remain separate blocks under full-matrix Muon, so fine-grained mixtures of experts need (5) in any case.
(5) If per-head or small expert blocks are kept, widen the margin: a 2\% safety factor or an fp16 iteration removed the failure in our runs. With head blocks, our two or three seeds per arm detected no difference in the final loss; with small experts, each fix had four runs without an event, three of them pre-registered.

\section{Expert blocks in the search}
\label{app:experts}
\begin{table}[t]
\caption{Expert blocks under full-matrix Muon with a bf16 iteration and a 1\% safety factor: orthogonalization divergences in all mixture-of-experts runs of our searches that logged them (SwiGLU experts on a 384-dimensional latent; all runs guarded except one of the two runs with 64 hidden units). Rates per $10^6$ expert-block steps (steps times experts times mixture-of-experts layers), with 95\% Poisson intervals.}
\label{tab:experts}
\centering
\small
\begin{tabular}{llrrrl}
\toprule
mixer & experts $\times$ hidden units & runs & steps & events & per $10^6$ block steps \\
\midrule
KDA 3:1 & 32--256 $\times$ 256 & 218 & 500{,}365 & 67 & 0.14 (0.11--0.18) \\
Gated DeltaNet 3:1 & 32, 128 $\times$ 256 & 12 & 40{,}050 & 7 & 0.29 (0.12--0.60) \\
softmax attention & 128 $\times$ 256 & 1 & 1{,}907 & 2 & 0.7 (0.09--2.7) \\
KDA 3:1 & 64 $\times$ 128 & 1 & 1{,}907 & 1 & 0.7 (0.02--4.2) \\
KDA 3:1 & 128 $\times$ 64 & 2 & 3{,}814 & 16 & 3.0 (1.7--4.8) \\
\bottomrule
\end{tabular}
\end{table}

\paragraph{Expert blocks.}
In a pre-registered comparison at equal total and active expert width (the first 700 steps of training, two or three seeds each, full-matrix Muon with the SVD guard), expert blocks with 64 hidden units failed 4.29 times per 1{,}000 steps (1.96--8.14), and those with 128 or 256 hidden units not once in 1{,}400 steps each; an fp16 iteration or a 2\% safety factor had no event in 8 runs (6 pre-registered, where the rate at 64 hidden units predicts 18.0).
Later phases of our search, reported in a companion paper~\citep{wang2026countrepeats}, trained KDA, Gated DeltaNet and attention-only models with a latent mixture of experts in all layers but the first, with full-matrix Muon and the SVD guard.
Each expert is a SwiGLU on a 384-dimensional latent with $h$ hidden units, and the weighted sum of the selected experts is normalized before it is projected back, $y=W_{\mathrm{up}}\,\mathrm{RMSNorm}\big(\sum_i p_i E_i(W_{\mathrm{down}}x)\big)$, plus a shared expert (our implementation of the latent mixture of experts of Kimi K3;~\citealp{kimik3,elango2026latentmoe}).
The expert blocks failed in every kind of model, and more often the smaller the experts (Table~\ref{tab:experts}).
With 256 hidden units the rate per block was about the same for 32, 64, 128 and 256 experts (0.12--0.19 per $10^6$ block steps), so the rate per step grew with the number of experts, from 0.05 per 1{,}000 steps with 32 experts to 0.08, 0.26 and 0.34 with 64, 128 and 256.
All 93 events were in the output blocks of experts ($h\times384$), 85 of them in the first three mixture-of-experts layers (Muon also makes the first such layer harder to balance;~\citealp{hernanz2026firstmoe}), and none in the input blocks of the same size, which feed the SwiGLU rather than the normalized sum.
The condition numbers of the failed expert blocks (median $10^{2.7}$, range $10^{1.3}$--$10^{3.6}$) were similar to those of the query and key blocks that failed.
In the guarded runs, 42 of the 89 events had infinite entries or entries at the largest finite float.
The one unguarded run (128 experts with 64 hidden units, 1{,}907 steps) had four events whose updates stayed finite, with entries up to $8.2\times10^{19}$; it finished at 3.2514, against 3.2503 for the guarded run, with two expert blocks still at entries of $6\times10^{16}$ and $9\times10^{17}$.
The run survived presumably because the normalization keeps a blown-up expert's scale out of the residual stream, just as in Step 3.5 Flash the network's final RMSNorm removes the magnitude of experts whose activations grew during training~\citep{step35flash}.
With an fp16 iteration or a 2\% safety factor, the same configuration had no event (final losses 3.2492 and 3.2472), where the two bf16 runs had 12 and 4.
Full-matrix Muon is thus no remedy for fine-grained experts~\citep{dai2024deepseekmoe}, but a larger safety factor or a more precise iteration is.

\paragraph{Stacked-expert orthogonalization (registered test).}
Orthogonalizing each layer's 128 expert output blocks jointly, as one 8,192$\times$384 matrix (as one public framework did before it switched to per-expert orthogonalization~\citep{xtuner1582}) did not detectably reduce the failure: 5 flagged blocks in 2,100 steps (three seeds) against 9 in 2,100 with per-expert orthogonalization (one-sided $p = 0.21$).
Stacking couples the experts' updates, so it is a different optimizer, not a fix of per-expert Muon; in our runs an expert's step grew with its momentum (median correlation 0.92), so rarely updated experts took smaller steps; its training loss at 700 steps differed by $+0.004$ nats, which three paired seeds cannot distinguish from zero (95\% interval $-0.017$ to $+0.025$).
We noticed the location of the flagged blocks only after the data, so it carries no test: none of the five flagged blocks was in the jointly orthogonalized output matrices; all were in the gate and input matrices, which were still orthogonalized per expert (in the per-expert runs, all nine were in the output matrices).

\end{document}